\documentclass[10pt,twocolumn,letterpaper]{article}

\usepackage[pagenumbers]{preprint}
\usepackage{makecell}
\usepackage{booktabs}
\usepackage{multirow}
\usepackage{graphicx}
\usepackage{pgfplots}
\usepackage{soul}
\usepackage{makecell}
\usepackage{array}
\usepackage{dsfont}
\usepackage{graphicx}
\usepackage[table,dvipsnames]{xcolor}
\usepackage{comment}
\usepackage[font=small]{caption}
\usepackage{rotating}

\usepackage{pifont}
\newcommand{\cmark}{\ding{51}}
\newcommand{\xmark}

\usepackage{enumitem}
\usepackage{xspace}
\newcommand{\model}{\texttt{SplatSlopes}\xspace}
\definecolor{linkblue}{rgb}{0.21,0.49,0.74}

\providecolor{barblue}{HTML}{2A78D6}
\providecolor{barred}{HTML}{E34948}
\providecolor{bargreen}{HTML}{008300}
\providecolor{baryellow}{HTML}{EDA100}
\providecolor{barorange}{HTML}{EB6834}
\providecolor{barviolet}{HTML}{6250D6}

\usepackage[pagebackref,breaklinks,colorlinks,allcolors=linkblue]{hyperref}

\title{\model: A Real2Sim2Real RGB-D Test-Time Training Framework for Humanoid Locomotion on Challenging Terrain}

\author{Aneesh Chavan \qquad Claudia Castagna \qquad Rohan Chandra\\
University of Virginia\\
{\tt\small \{jqw4ax,dke5td,aar8xx\}@virginia.edu}
}

\begin{document}

\twocolumn[{%
\renewcommand\twocolumn[1][]{#1}%
\maketitle
\begin{center}
    \centering
    \captionsetup{type=figure}
    \includegraphics[width=\textwidth]{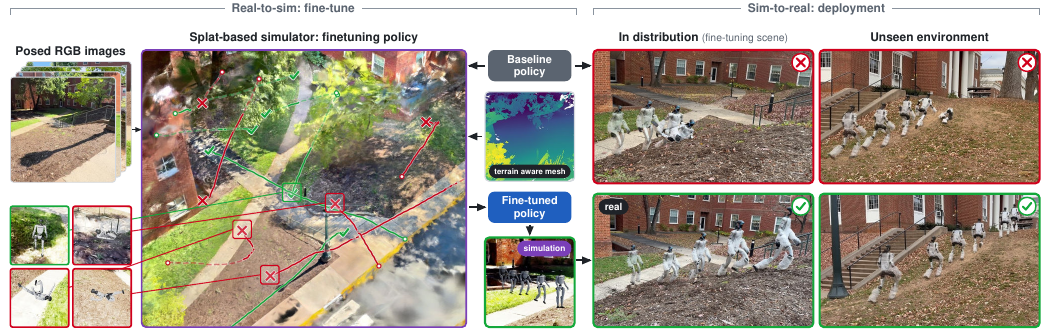}
    \captionof{figure}{
    \textbf{Framework overview:}
    In our proposed framework we generate digital twins of real environments from RGB videos and finetune humanoid locomotion policy checkpoints on them. Finetuned policies are deployed in the real world and show improved performance on both the real twin and unseen environments. Our framework is agnostic to training method and embodiment.}

    \label{fig:cover}
\end{center}%
}]

\begin{abstract}
\vspace{-20pt}

We aim to enable humanoid robot locomotion policies trained in simulation to generalize to unseen, real-world environments by overcoming domain shift, also known as closing the sim2real gap. A growing area of research focuses on doing so through test-time training via Real2Sim2Real environment generation. This paradigm is relatively unexplored for photorealistic RGB-based test-time training of RL locomotion policies. Most state-of-the-art Real2Sim2Real frameworks for humanoid locomotion are either limited to depth and proprioception or do not use RGB information to its full potential. In this paper, we demonstrate that 3D Gaussian Splatting can be utilized effectively to generate novel views for RGB-based test-time training and can inform terrain properties. To test the limits of our framework, we finetune and evaluate state-of-the-art humanoid locomotion policies in challenging outdoor terrain with varying geometry and terrain type.
Finetuning in our environments leads to more robust locomotion, adaptation to specific scenes without catastrophic forgetting, higher generalization to out of distribution velocities up to $2.0\text{ms}^{-1}$ and a $23$ percentage point increase in success rate on average across a variety of policies, embodiments and environments. Finetuned policies are validated and deployed on a humanoid platform.

\end{abstract}
    
\vspace{-15pt}

\section{Introduction}
\label{sec:introduction}

Mobile robots are increasingly being deployed in the form of autonomous vehicles, in households and factories, and for surveying and exploration. However, challenging outdoor environments require sophisticated embodiments and locomotion methods. Legged robots can traverse irregular and challenging terrain but training robust locomotion policies for them is an open problem. 
All legged locomotion policies must manage multiple joints, stability and complex dynamics but humanoid locomotion is especially difficult. Compared to quadrupeds, humanoids have fewer feet to maintain stability, more joints to work with and must constantly work to keep their balance. 
They are not without advantages: humanoid robots are designed to operate in environments and with tools made for humans. Given their potential utility, there is a strong need for robust humanoid locomotion policies.

State-of-the-art methods pre-train locomotion policies on human trajectories \cite{peng2021amp, deepMimic} and post-train in a simulator using reinforcement learning (RL). The latter provides accurate dynamics simulation \cite{genesis}, ground-truth kinematic information, and allows massively parallel, GPU-accelerated training \cite{nvidia2025isaaclabgpuacceleratedsimulation}. However, RL policies converging in simulation experience a marked drop in performance when deployed in the real world due to domain shift, also known as the sim2real gap \cite{zhao2020sim2real, da2025sim2real}. For instance, a locomotion policy may learn to walk in simulators with simplified physics, with multiple assumptions about contact dynamics, terrain seen during training, physical robot parameters and external forces on the robot but fail to generalize to the real world.

Active research on closing the sim2real gap either trains more robust policies or develops more realistic simulations. On the policy side, residual network learning training and delta action learning modify policies to maximize performance under domain shift. The gap can also be bridged from the environment side: training environments must accurately simulate sensing and dynamics to enable policies to generalize. Among the second category, the Real2Sim2Real paradigm~\cite{zhu2026ttt, zhuang2026deepwholebodyparkour, allshire2025visualimitationenablescontextual} in particular has been gaining increasing attention due to its ability to use real-world priors to synthesize digital twins of real environments paired with a physics engine, producing simulators with accurate sensor inputs and system dynamics. Real2Sim2Real enables environment-specific (especially new unseen environments) policy finetuning at test time in simulation before deployment on a newly encountered terrain. This is also known as test-time training and is a critical step in modern robot deployments.

Most Real2Sim2Real frameworks are limited to depth and proprioception only---modalities which are necessary, but not sufficient. For instance, RGB is needed to look ahead and plan for obstacles that cannot be captured via depth (\textit{e.g.} flat obstacles like a puddle of water or a small pile of leaves). Frameworks that do include RGB information do not use the semantic information it carries to its full extent.  A long-held belief in the robot learning community is that while per-scene Real2Sim2Real methods based on NeRF and 3DGS excel in photorealistic view synthesis and may extend to physical interaction, the overall workflow is often computationally intensive, time-consuming, and requires special expertise, making it incompatible with the rapid adaptation requirements of test-time training~\cite{zhu2026ttt}.

Challenging this perspective, we present SplatSlopes: a Real2Sim2Real RGB-D test-time training framework for humanoid locomotion on challenging terrain. 
We demonstrate that 3D Gaussian Splatting can be used as a source of appearance and geometry and can inform terrain properties for RGB-based test-time training. We generate photorealistic splat-based digital twins of real-world environments with accurate geometry and terrain properties and finetune an RL humanoid locomotion policy at test-time in them to adapt them to that specific scene. To test the limits of our framework, we evaluate the state-of-the-art humanoid locomotion policies~\cite{zhu2026hiking, olkin2026chasingautonomy, escontrela2025gaussgym} in challenging outdoor terrains with variations across geometry, elevation, and terrain type. 
We observe that finetuning locomotion policies at test time using our framework results in higher robustness to challenging terrain, greater generalization to unseen environments and command velocities, across a variety of baseline humanoid locomotion policies and embodiments.
To summarize, our contributions are as follows:
\begin{enumerate}
    \item A Real2Sim2Real Gaussian-splatting-based pipeline to generate splat-based simulation environments for humanoid locomotion.
    \item An embodiment and input modality agnostic test-time training strategy.
    \item A demonstration of the role of RGB information in locomotion through terrain-specific learned behaviors.
    \item Policies validated in the real world.
\end{enumerate}

\section{Related Work}
\label{sec:related_works}

\subsection{Locomotion in Challenging Terrains}

Locomotion methods in challenging terrain need to address irregular geometry and varying terrain properties. One family of methods consumes terrain information directly. Jenelten \etal \cite{jenelten2022tamols} optimize for foot placement and body pose for a quadruped using a height-map from a LiDAR sensor, Olkin \etal \cite{olkin2025layeredmpc} use a sampling method to select footholds on quadruped and humanoids, Tsounis \etal \cite{tsounis2020deepgaitplanningcontrolquadrupedal} determine footholds using deep RL and Compton \etal \cite{compton2026terrainconsistent} adjusts a reference motion based on depth input so footholds correspond with the environment.

Another group of methods learn geometry from exteroception instead of using sensor information directly. Miki \etal \cite{miki2022wild} use attention to fuse height-map and proprioceptive information to predict actions. He \etal \cite{he2025attentionbasedmapencodinglearning} encode height-maps to train end to end RL controller while Wang \etal \cite{wang2025beamdojo} use them to penalize unstable footholds. Ben \etal \cite{ben2025gallant} navigate overhead and lateral obstacles with LiDAR information.  \cite{allshire2025visualimitationenablescontextual} generates a pointcloud environment from monocular RGB videos and trains multiple whole-body skills including traversing staircases.

Some methods are blind: they only use proprioception and handle challenging terrain implicitly. Lee \etal \cite{lee2020challenging} use RL with privileged information and randomized terrain to train policies while Radosavovic \etal \cite{radosavovic2024nexttoken, radosavovic2024realworld, radosavovic2024terrain} use blind transformers to autoregressively predict actions and in-context adaptation to handle challenging terrain.

Another set of methods aims to estimate terrain properties directly. Exteroception-based methods train visual decoders \cite{wellhausen2019whereshouldiwalk, chen2024terrainparams}, VLMs \cite{peng2024friction} or a combination of visual and tactile data \cite{ewen2022these, ewen2024youvegotfeelbelieve} to predict terrain properties.
Proprioception-based methods detect and correct slippage for wheeled \cite{dimastrogiovanni2020terrain, sebastian2019support} and quadruped robots \cite{jenelten2019slippery}. Traversability-aware navigation methods such as \cite{zhang2025traversability, weerakoon2023vapor, prajapati2025spectralsignaturemappingrgb} avoid the problem by planning trajectories to avoid challenging terrain altogether. However, none of these methods are designed for bipedal locomotion.

\subsection{Reducing the Sim2Real Gap}

Techniques that train more robust policies perturb sensor readings and physical properties \cite{peng2018sim2realDR}, unify real and simulated domains into a shared feature space \cite{zhao2020sim2real} or learn to modify a base policy's output actions \cite{guo2026sparrsimulationbasedpoliciesasymmetric}. Methods that improve simulation fidelity generate realistic dynamics by manually tuning simulator dynamics \cite{zhao2020sim2real, da2025sim2real}, adapting simulator parameters based on real rollouts \cite{chebotar2019simopt} or adding learned corrective actions so simulated actions resemble real rollouts. 

Gaussian splatting (3DGS) \cite{kerbl20233d} has seen significant use in robotics with training environments comprising a Gaussian splat and a collision mesh. 
Yu \etal \cite{yu2024lucidsim} benchmark their system with hybrid 3DGS-mesh environments. Chen \etal \cite{chen2026quadverse} train a visual navigation policy for quadrupeds while Zhu \etal 
\cite{zhu2025vrrobo} also train a locomotion policy.  LEGS \cite{kim2026legslocomanip} and VLK \cite{wang2026vlklocomanip}  finetune a pretrained VLA for humanoid loco-manipulation but their scenes have flat floors and non-challenging terrain. GaussGym \cite{escontrela2025gaussgym} trains a locomotion policy for bipedal and quadrupedal robots on outdoor environments but with uniform friction.  Our framework instead finetunes multiple humanoid locomotion policies on captured outdoor terrain with per-material friction.

Test-time training adapts robot policies to specific environments encountered during deployment by finetuning on data from that environment. Jiang \etal \cite{jiang2026robotttcontextscalingrobot} and Liu \etal \cite{liu2026ontheflyvlaadaptationtesttime} perform test-time training for VLAs, and in TTT-Parkour, Zhu \etal \cite{zhu2026ttt} do so for locomotion. TTT-Parkour generates simulated mesh-only environments for a single route consisting of a handful of platforms that render only depth information. Our method generates RGB-D environments of large outdoor scenes and is agnostic to policy and embodiment.

\section{Background and Problem Formulation}
\label{sec:background}

\subsection{Gaussian Splatting}
\label{sec:splatting}

Derived from graphics research, Gaussian splatting \cite{kerbl20233d} is a neural 3D reconstruction technique that trains a collection of colored Gaussian distributions with posed RGB images as input. Formally, a Gaussian splat \cite{kerbl20233d} is a set of 3D Gaussian distributions parameterized by a mean, covariance, opacity and spherical harmonic coefficients for color. 

To render an image, Gaussians are projected onto the camera plane, sorted by depth and alpha-blended to synthesize a novel image. Given a depth-sorted set of Gaussians $\mathcal{N}$ that are projected onto  pixel $x$, each parameterized by projected mean, projected covariance, opacity and color $\{\mu_i', \Sigma_i', o_i, c_i\}$, the rendered per-pixel color is given by:
\begin{align}
C(x) &= \sum_{i \in \mathcal{N}} c_i \, \alpha_i \prod_{j=1}^{i-1} (1-\alpha_j), \\
\alpha_i &= o_i \exp\!\left(-\tfrac{1}{2}(x-\mu_i')^\top \Sigma_i'^{-1} (x-\mu_i')\right)
\end{align}

Importantly, as this rendering process is differentiable, learning a reconstruction can be reframed as a photometrically constrained optimization problem. As a consequence, the parameters of each Gaussian can be learned to fit a series of posed-RGB images with a combination of an $L_1$ and D-SSIM loss between a ground-truth image and a predicted image from the same camera pose. The total loss is $\mathcal{L} = (1- \lambda)\mathcal{L}_1 + \lambda \mathcal{L}_{\text{D-SSIM}}$ with $\lambda = 0.2$ in \cite{kerbl20233d}. During this process, Gaussians are adaptively cloned to fill out underpopulated regions, split to represent high-frequency details or pruned if they are too transparent. 

We choose to use Gaussian splatting because of its photorealism, quick rendering time and because it does not require any sensors past a consumer smartphone camera. Modern training techniques \cite{ye2024gsplatopensourcelibrarygaussian} can train splats with millions of Gaussians in minutes.

\subsection{Training Humanoid Robot Locomotion via RL}

Training RL policies for humanoid locomotion can be formulated as a partially observable Markov decision process (POMDP) expressed via $\langle \mathcal{S}, \mathcal{A}, \mathcal{T}, \mathcal{R}, \mathcal{O}, \Omega, \gamma \rangle$. Here $\mathcal{S}$ is the state space consisting of the joint angle configurations, $\mathcal{A}$ is the action space and comprises 2D velocity and angular velocity for each joint, denoted by $(v_x, v_y,  \omega)$, $\mathcal{T}: \mathcal{S} \times \mathcal{A} \rightarrow \mathcal{S}$ is the transition function, $\mathcal{R}: \mathcal{S} \times \mathcal{A} \rightarrow \mathbb{R}$ is a scalar reward function, $\gamma$ is the discount factor and $\mathcal{O}$ is the observation space comprising proprioceptive information, command velocities and optionally RGB and depth information. At each timestep, given the history of observations and actions $(o_0, a_0, \ldots, a_{t-1}, o_t)$, a locomotion policy $\pi$ predicts the probability of action $a_t$. The predicted action then drives the new state (joint configurations) via inverse kinematics using a PD controller.

The optimal policy $\pi^*$ can be trained using RL by maximizing the expected return over a discounted horizon as follows: 
\begin{equation}
\pi^\star = \operatorname*{argmax}_{\pi}\;
  \mathbb{E}_{\tau \sim \pi}\!\left[\sum_{t=0}^{\infty} \gamma^{k} \mathcal{R}_t(s_t, a_t)\right]
  \label{eq: default_rl_objective}
\end{equation}
\noindent The form of the observation term varies from method to method depending on robot embodiment, available sensors, the number of history frames used, etc. Similarly, different methods use different reward functions. Deep RL methods may train policy $\pi$ to output actions to mimic a reference gait \cite{deepMimic}, finetune in RL from scratch, or a mixture of both.

\subsection{Problem Formulation}

The RL objective behaves differently depending on the environment. Simulated environments $S$ and the real world $R$ have different appearances and dynamics, resulting in different transition functions $\mathcal{T}_S$ and $\mathcal{T}_R$. Hence, the optimal policy $\pi^\star_S$ trained in $S$ may not maximize the reward when deployed in $R$. The sim2real gap $g$ experienced by $\pi^\star_S$ when trained in $S$ and deployed in $R$ may be described as:

{\small\begin{equation}
    g = \left| \mathbb{E}_{\tau \sim P(S|\pi^\star_S)}\!\left[\sum_{t=0}^{\infty} \gamma^{t} r_t\right]
    -
    \mathbb{E}_{\tau \sim P(R|\pi^\star_S)}\!\left[\sum_{t=0}^{\infty} \gamma^{t} r_t\right]
    \right|
    \label{eq: sim2real_gap}
\end{equation}}

\noindent One strategy to minimize $g$ is to frame it directly as an optimization problem. Formally,
\begin{equation}
    \min_{\pi_S \in \Pi_s} g
\end{equation}
\noindent where $\Pi_s$ is a distribution over $\pi_S$ formed by finetuning the latter via domain randomization over $S$.
In this paper, we instead formulate an alternative approach to narrow this gap through more accurate simulation environments, that is, $S \rightarrow R$. By generating digital twins of $S$, we hope that in the limit, $\mathcal{O}_S \to \mathcal{O}_R$ through photorealistic environments and $\mathcal{T}_S \to \mathcal{T}_R$ through accurate terrain properties and geometry. More formally,
\begin{equation} 
\min_{ \substack{\mathcal{O}_S - \mathcal{O}_R < \epsilon_{\mathcal{O}} \\ \mathcal{T}_S - \mathcal{T}_R < \epsilon_{\mathcal{T}}} } g 
\end{equation}

\begin{figure*}[t]
  \centering
  \includegraphics[width=\linewidth]{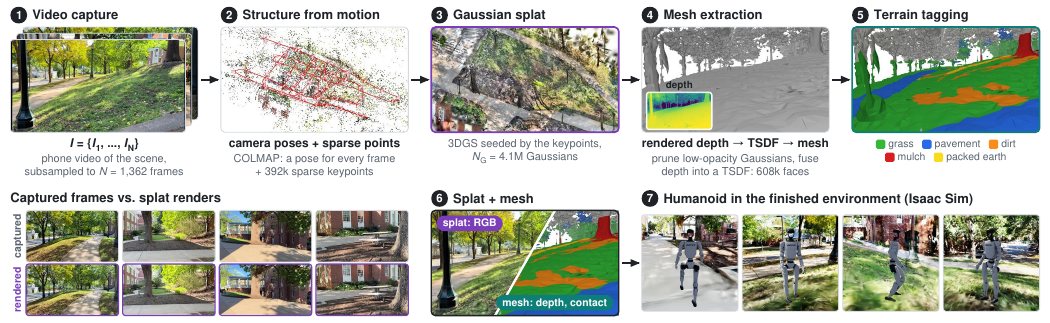}
  \caption{\textbf{Overview of proposed Real2Sim2Real framework}. RGB frames are sampled from a video and posed with SfM. We use them to train a Gaussian splat, extract a mesh with a TSDF and label mesh faces according to terrain. The splat and mesh are exported as a simulator-ready training environment.}
  \label{fig:pipeline}
\end{figure*}
\section{Methodology}
\label{sec:methodology}

Accurate digital twin training environments for humanoid robot locomotion must simultaneously capture the physics, geometry, and visual appearance of the real world. For this purpose, we reconstruct real environments with Gaussian splats and use them to derive a collision mesh with accurate geometric properties (see Figure~\ref{fig:pipeline} for an overview). The splat generates RGB information while the mesh is used to render depth and simulate environment dynamics. This hybrid approach gives us the best of both modalities: the splats keep sensor inputs photorealistic while the mesh keeps the physics intact. 

\subsection{Environment Generation}
Our environment generation pipeline takes a sequence of RGB images $\mathcal{I} = \{I_1, I_2, ..., I_N\}$ captured in a scene $R$ as input and returns a digital twin $S = (G, M)$
where $G$ is a Gaussian splat with $N_G$ Gaussians and $M$ is a triangle mesh of $N_F$ faces, each tagged with an integer $m_k$ representing material and used to assign per-face terrain properties. Our pipeline is divided into stages numbered and illustrated in Fig. \ref{fig:pipeline}.

\paragraph{Reconstruction} In stage 1, we subsample a video capture to obtain $\mathcal{I}$. Captures with multiple views of objects and terrain features, high coverage and no rapid motions result in high quality splats. Stage 2 uses COLMAP's structure-from-motion algorithm \cite{schoenberger2016sfm, schoenberger2016mvs} to generate image landmarks and correspondences between them, and uses them to jointly optimize camera intrinsics, landmark locations in 3D and poses for each image. 

These poses are used to train a Gaussian splat in stage~3. The splat is initialized with Gaussians placed at landmark locations and then trained according to the procedure in Sec.~\ref{sec:splatting}. We prune translucent floating artifacts and fuzzy surface artifacts that interfere with mesh generation by filtering out low opacity Gaussians. In stage 4 we render depth images of our scene and integrate them into a TSDF volume as per \cite{Curless1996AVM}. Running marching cubes on this TSDF's zero level set results in a surface-aligned mesh of our environment aligned with our splat. 

\begin{figure*}[]
  \centering
  \includegraphics[width=\textwidth]{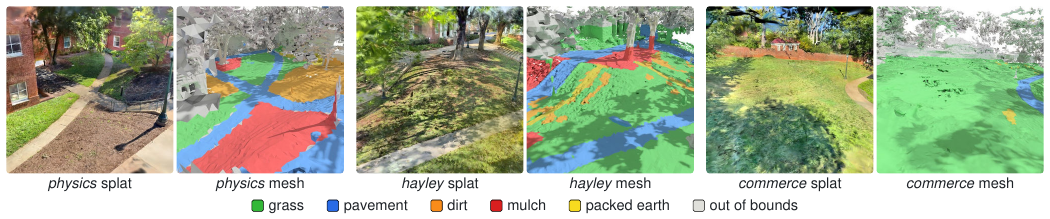}
  \caption{\textbf{Splat environments and meshes:} Overhead views of the three splat environments used in Sec.~\ref{sec:experiments}.
  }
  \label{fig:overhead_splat}
\end{figure*}

\paragraph{Terrain tagging} Stage 5 involves using the splat as a visual guide to assign mesh faces material IDs in our open-sourced GUI. Each material is given different contact dynamics: in our experiments, we tag faces as: grass, pavement, dirt, mulch and packed earth. Faces are assigned single static and dynamic friction coefficient values corresponding to their real-world equivalent. Due to space constraints, exact material values can be found in the appendix. 
Poses generated with COLMAP are in an arbitrary scale and rotation. Since the mesh is aligned with the splat by construction, we can jointly scale and rotate them using real measurements taken in the scene as a point of reference. In stage 6, we correct, combine and export splat and mesh into a simulation-ready environment.
Fig. \ref{fig:overhead_splat} shows 3 splat-mesh environments: \textit{physics}, \textit{hayley} and \textit{commerce}; along with their tagged terrain meshes. 

These environments feature multiple adjacent patches of terrain over irregular geometry. The whole pipeline takes an hour and a half to go from video capture to an environment ready to be used in training. Table \ref{tab:pipeline_time} lists the average time taken to generate the \textit{hayley} environment from 1362 input images capturing an area spanning $243.3\ \text{m}^2$. SfM takes up the most time, and this estimate can be significantly brought down with fewer images and smaller scenes. 

\subsection{Policy Finetuning}

Our finetuning is agnostic to model architecture and training recipe. Given an RL locomotion policy, its original reward function, training regimen, and hyperparameters are unchanged. We only modify the environment and high-level velocity commands given to the humanoid. 

\begin{figure}[]
  \centering
  \includegraphics[width=0.75\columnwidth]{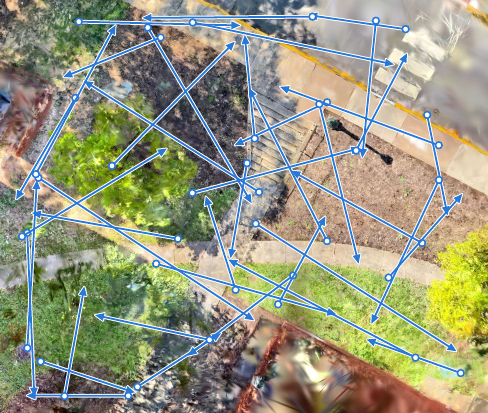}
  \caption{\textbf{Example routes:} 40 paths (in blue) used during training projected onto the \emph{physics} environment.}
  \label{fig:route_example}
\end{figure}

In each episode, we generate a ``path'', parameterized by a start and goal along with a randomly chosen target velocity $v \in [0.3, 1.0]\ \text{ms}^{-1}$. Paths may span multiple patches of terrain and slopes of varying height and gradient, but may not have obstacles along them that cannot be walked over. Figure \ref{fig:route_example} visualizes generated paths. Humanoids are spawned at the starting point facing the goal, given 1 second to get their footing and are then given a velocity input $(v_x, v_y) = (v, 0)$ in the robot's local frame, where $v$ ramps to $v_{target}$ at an acceleration of $1\ \text{ms}^{-2}$. An episode is terminated if the robot falls or reaches within $2$m of the goal. Twenty percent of episodes are trained on the original task to prevent catastrophic forgetting.
We observed that the policies tend to turn away from the end goal when walking on irregular terrain. To remedy this, we supply a corrective angular velocity command $\omega$ defined as:
\begin{align}
  \psi_{\mathrm{ref}} &= \operatorname{atan2}\!\left(y_{\mathrm{goal}} - y_{\mathrm{robot}},\; x_{\mathrm{goal}} - x_{\mathrm{robot}}\right), \\
  e_\psi &= \operatorname{atan2}\!\left(\sin(\psi_{\mathrm{ref}} - \psi),\; \cos(\psi_{\mathrm{ref}} - \psi)\right), \\
  \omega &= \operatorname{clip}\!\left(k_\psi\, e_\psi,\; -\omega_{\max},\; \omega_{\max}\right), \qquad k_\psi = 2,
\end{align}
$\omega_\text{max}$ is set to the maximum yaw command seen in training. The humanoid's initial heading is perturbed by $\omega_{h} \in [-0.05, 0.05]$  and joint angles by $\omega_{j} \in [-0.05, 0.05]^{N_a} $.

\begin{figure}[]
  \centering
  \includegraphics[width=\columnwidth]{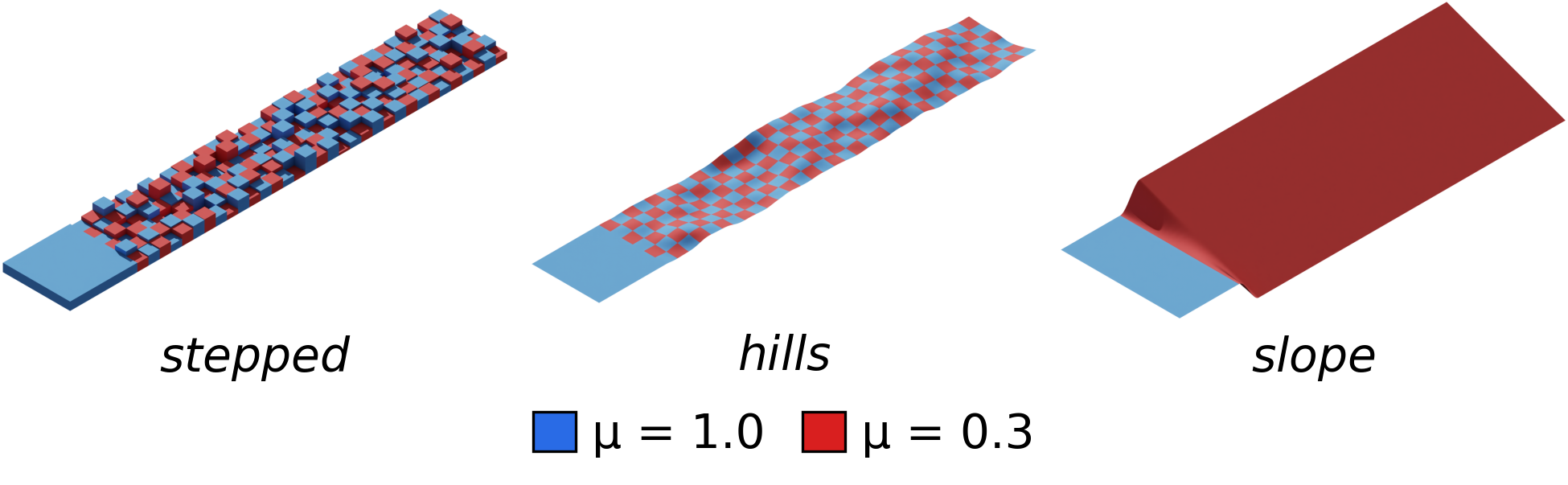}
  \caption{\textbf{Overhead views of synthetic environments:} Examples of each of the three synthetic environments used. Layouts are randomized and difficulty level can be controlled.
  }
  \label{fig:overhead_synthetic}
\end{figure}

\begin{table}[]
  \centering
  \small
  \setlength{\tabcolsep}{6pt}
  \renewcommand{\arraystretch}{1.1}
  \begin{tabular}{@{}lr@{}}
    \toprule
    Pipeline stage & Time (minutes) \\
    \midrule
    Video capture                 & $\sim15$  \\
    SfM                           & $50.5$ \\
    Gaussian splat training       & $14.2$\\
    Mesh / collision extraction   & $3.6$ \\
    Terrain tagging               & $\sim10$  \\
    \midrule
    \textbf{Total}                & \textbf{$\sim93.3$} \\
    \bottomrule
  \end{tabular}
  \caption{Time taken by each stage of our pipeline for the \textit{hayley} environment.}
  \label{tab:pipeline_time}
\end{table}

\noindent\textbf{Modality expansion.} We also experiment with adding new modalities to existing checkpoints. Specifically, we initialize an encoder to embed depth or RGB images into latents and expand the first layer of the action decoder to process this new latent information. These changes are applied to both actor and critic models for A2C-style training like in \cite{zhu2026hiking} and \cite{olkin2026chasingautonomy}. The encoder and the new weights in the action decoder are finetuned alongside the base policy's weights. To prevent this new modality from destroying the base policy's capabilities, following \cite{zhang2023addingconditionalcontroltexttoimage} we initialize the new action decoder weights with zeroes. Encoder weights are initialized randomly. Since a stable value function is essential for effective training, we freeze the actor model before finetuning with the new encoder begins and only train the critic for $300$ iterations.

\section{Experiments}
\label{sec:experiments}

In this section, we aim to answer the following questions:
\begin{enumerate}
    \item Does finetuning locomotion policies on our digital twin environments improve their overall performance?
    \item How generalizable and robust are policies finetuned in this manner?
    \item Does RGB information contribute to useful, emergent behavior?
    \item Do finetuned policies transfer to the real world?
\end{enumerate}

\subsection{Environments, Baselines, and Implementation}
During testing, we generate synthetic lanes and held-out paths on splats not seen during finetuning. We use the same yaw correction and velocity ramp used during training.
For a traversal to be considered successful, the humanoid spawned at the start location must reach within 2 meters of the goal with a chosen command velocity. Additionally, it must stay upright for 4 seconds under zero velocity commands after arriving to ensure it has not simply fallen into the goal.

\noindent\textbf{Baselines.} To show that our strategy is agnostic to pretraining method, we examine and finetune three humanoid locomotion methods in this work: Hiking in the Wild (HitW) \cite{zhu2026hiking}, Chasing Autonomy (CA) \cite{olkin2026chasingautonomy} and GaussGym \cite{escontrela2025gaussgym}. 
These methods construct $\pi$ and $S$ in subtly different ways. All three methods use PPO \cite{schulman2017proximalpolicyoptimizationalgorithms} to train their policies.

HitW trains a Mixture-of-Experts policy using a CNN encoder for depth images and an AMP-style \cite{peng2021amp} discriminator in an asymmetric actor-critic framework. 
Policies are trained in a series of synthetic environments consisting of stairs, ramps and square obstacles. HitW penalizes stepping on terrain edges and generates routes that start and end on flat patches. GaussGym uses a single-stage asymmetric actor-critic framework, with LSTMs decoding proprioception and DINOv2 \cite{dinov2} encoded RGB inputs into joint position offset actions and dense voxel predictions of terrain near the robot's feet. GaussGym trains on hybrid splat-mesh environments with uniform terrain properties. CA trains proprioception-only humanoid walking and running locomotion policies in two stages. It first pretrains a policy through mimic-style reference tracking on human gait data and then finetunes policies on flat ground through RL with a CLF-RL \cite{li2025clfrlcontrollyapunovfunction} reward term.

\paragraph{Synthetic environments.} To compare finetuning on synthetic environments and splat environments, we design procedurally generated environments that mimic rough terrain in the real world, visualized in Fig. \ref{fig:overhead_synthetic}. As in \cite{zhu2026hiking}, we design increasingly harsh versions of each terrain. \textit{Steps} and \textit{Hills} environments are partitioned into a checkerboard of $1\,\text{m}^2$ patches that alternate between stable patches of $\mu = 1.0$ and slippery ones of $\mu \in [0.2,0.7]$. Slopes receive one such friction value. We color these patches with a map between friction and color values derived from a splat environment. Mesh faces of each material type are randomly sampled and the nearest Gaussian's color is recorded to generate a color distribution for each material. 

We test on 3 splat-based environments: \textit{physics}, \textit{hayley} and \textit{commerce}; and the 3 synthetic environment types, \textit{Steps}, \textit{Slopes} and \textit{Hills}, visualized in Figs.~\ref{fig:overhead_splat} and~\ref{fig:overhead_synthetic} respectively. Synthetic environment tests consist of 250 routes evenly spread out over 5 difficulty levels on unseen terrain configurations. Splat environment tests consist of 400 randomly chosen routes in each environment. Evenly sized groups of tests receive different command velocities with magnitudes chosen $v \in \{0.5, 0.75, 1.0, 1.5, 2.0\}\text{ms}^{-1}$. Out of these velocities, $\{0.5, 0.75, 1.0\}\text{ms}^{-1}$ were seen during training while $\{1.5, 2.0\}\text{ms}^{-1}$ are out-of-distribution. Humanoids are perturbed the same as during training. Environments are generated on an RTX 6000 Blackwell. All policies are finetuned with 4096 environments per GPU in parallel across 2 RTX 6000 Blackwell GPUs for 10k iterations.

We train HitW, CA's walking policy and GaussGym from scratch as described. Then we finetune these base models on splat environments and on a curriculum of our synthetic environments like in \cite{zhu2026hiking}. Additionally, we finetune models to test the effect of adding new modalities of information to the policy with a new encoder and layer expansion as described in Sec.~\ref{sec:methodology}. Since \cite{olkin2026chasingautonomy} uses only proprioception, we evaluate the effect of adding just a depth encoder as well as both RGB and depth. 
RGB-D finetunes expand models to use RGB information and depth if applicable. Depth-only finetunes similarly expand models to use depth if applicable. Due to space constraints, an exhaustive comparison of finetune modalities and platforms can be found in the appendix.

\providecommand{\srcip}[2]{#1\,{\scriptsize #2}}

\begin{table*}[t]
  \centering
  \small
  \setlength{\tabcolsep}{2.5pt}
  \renewcommand{\arraystretch}{1.15}
  \begin{tabular*}{\textwidth}{@{}l@{\extracolsep{\fill}} *{6}{c}@{}}
    \toprule
    Method
      & \textit{Steps} & \textit{Hills} & \textit{Slopes} & \textit{physics} & \textit{hayley} & \textit{commerce} \\
    \midrule

    HitW \cite{zhu2026hiking}
      & \srcip{56.4}{$\pm$2.5} & \srcip{60.5}{$\pm$2.7} & \srcip{33.8}{$\pm$2.6} & \srcip{65.8}{$\pm$2.1} & \srcip{33.5}{$\pm$2.1} & \srcip{48.6}{$\pm$2.2} \\
    HitW \cite{zhu2026hiking} + Depth-only finetune (\textit{synthetic})
      & \srcip{\underline{59.5}}{$\pm$2.5} & \srcip{62.7}{$\pm$2.7} & \srcip{40.6}{$\pm$2.7} & \srcip{71.0}{$\pm$2.0} & \srcip{40.7}{$\pm$2.2} & \srcip{57.1}{$\pm$2.2} \\
    HitW \cite{zhu2026hiking} + Depth-only splat finetune (\textit{physics})
      & \srcip{49.5}{$\pm$2.5} & \srcip{\underline{77.0}}{$\pm$2.3} & \srcip{41.8}{$\pm$2.7} & \srcip{\textbf{90.2}}{$\pm$1.3} & \srcip{\underline{61.3}}{$\pm$2.1} & \srcip{\underline{67.7}}{$\pm$2.0} \\
    HitW \cite{zhu2026hiking} + RGB-D splat finetune (\textit{physics})
      & \srcip{51.1}{$\pm$2.5} & \srcip{75.9}{$\pm$2.4} & \srcip{\underline{45.1}}{$\pm$2.8} & \srcip{\underline{89.8}}{$\pm$1.3} & \srcip{54.9}{$\pm$2.2} & \srcip{64.3}{$\pm$2.1} \\
    HitW \cite{zhu2026hiking} + RGB-D splat finetune (\textit{hayley})
      & \srcip{\textbf{62.9}}{$\pm$2.4} & \srcip{\textbf{80.2}}{$\pm$2.2} & \srcip{\textbf{50.3}}{$\pm$2.8} & \srcip{83.5}{$\pm$1.6} & \srcip{\textbf{77.0}}{$\pm$1.8} & \srcip{\textbf{75.0}}{$\pm$1.9} \\
    \specialrule{0.6pt}{2pt}{2pt}

    CA \cite{olkin2026chasingautonomy}
      & \srcip{0.0}{$\pm$0.1} & \srcip{9.8}{$\pm$1.6} & \srcip{19.2}{$\pm$2.2} & \srcip{5.2}{$\pm$1.0} & \srcip{0.5}{$\pm$0.3} & \srcip{0.9}{$\pm$0.4} \\
    CA \cite{olkin2026chasingautonomy} + Depth-only finetune (\textit{synthetic})
      & \srcip{0.0}{$\pm$0.1} & \srcip{0.0}{$\pm$0.2} & \srcip{0.0}{$\pm$0.2} & \srcip{0.8}{$\pm$0.4} & \srcip{0.1}{$\pm$0.1} & \srcip{0.1}{$\pm$0.1} \\
    CA \cite{olkin2026chasingautonomy} + Depth-only splat finetune (\textit{physics})
      & \srcip{\underline{15.4}}{$\pm$1.8} & \srcip{\underline{45.2}}{$\pm$2.8} & \srcip{\underline{30.4}}{$\pm$2.5} & \srcip{\underline{67.0}}{$\pm$2.1} & \srcip{38.0}{$\pm$2.1} & \srcip{42.0}{$\pm$2.2} \\
    CA \cite{olkin2026chasingautonomy} + RGB-D splat finetune (\textit{physics})
      & \srcip{14.5}{$\pm$1.8} & \srcip{42.9}{$\pm$2.7} & \srcip{27.4}{$\pm$2.5} & \srcip{65.2}{$\pm$2.1} & \srcip{\underline{38.2}}{$\pm$2.1} & \srcip{\underline{43.5}}{$\pm$2.2} \\
    CA \cite{olkin2026chasingautonomy} + RGB-D splat finetune (\textit{hayley})
      & \srcip{\textbf{30.9}}{$\pm$2.3} & \srcip{\textbf{61.6}}{$\pm$2.7} & \srcip{\textbf{32.2}}{$\pm$2.6} & \srcip{\textbf{72.5}}{$\pm$2.0} & \srcip{\textbf{50.9}}{$\pm$2.2} & \srcip{\textbf{59.2}}{$\pm$2.2} \\
    \specialrule{0.6pt}{2pt}{2pt}

    GaussGym \cite{escontrela2025gaussgym} blind
      & \srcip{5.2}{$\pm$1.1} & \srcip{\underline{33.0}}{$\pm$2.6} & \srcip{\underline{20.1}}{$\pm$2.2} & \srcip{31.3}{$\pm$2.0} & \srcip{8.9}{$\pm$1.3} & \srcip{13.5}{$\pm$1.5} \\
    GaussGym \cite{escontrela2025gaussgym} RGB
      & \srcip{\textbf{6.5}}{$\pm$1.2} & \srcip{32.2}{$\pm$2.6} & \srcip{15.4}{$\pm$2.0} & \srcip{26.2}{$\pm$1.9} & \srcip{6.9}{$\pm$1.1} & \srcip{13.1}{$\pm$1.5} \\
    GaussGym \cite{escontrela2025gaussgym} + RGB splat finetune (\textit{physics})
      & \srcip{3.9}{$\pm$1.0} & \srcip{24.9}{$\pm$2.4} & \srcip{14.4}{$\pm$1.9} & \srcip{\textbf{40.4}}{$\pm$2.1} & \srcip{\underline{13.3}}{$\pm$1.5} & \srcip{\underline{19.6}}{$\pm$1.7} \\
    GaussGym \cite{escontrela2025gaussgym} + RGB splat finetune (\textit{hayley})
      & \srcip{\underline{6.1}}{$\pm$1.2} & \srcip{\textbf{48.3}}{$\pm$2.8} & \srcip{\textbf{28.1}}{$\pm$2.5} & \srcip{\underline{38.2}}{$\pm$2.1} & \srcip{\textbf{14.7}}{$\pm$1.6} & \srcip{\textbf{21.3}}{$\pm$1.8} \\
    \bottomrule
  \end{tabular*}
  \caption{Success rate (\%, higher is better) pooled over five commanded velocities (0.5, 0.75, 1.0, 1.5 and 2.0\,m\,s$^{-1}$; 1500, 1250, 1250, 2000, 2000, 2000 episodes per scene). Within each method family, best results are in \textbf{bold} and second best are \underline{underlined}.}
  \label{tab:sim2sim_results}
\end{table*}

\subsection{Environment-Specific Finetuning}

\textbf{Success rate:} Table~\ref{tab:sim2sim_results} shows the success rate of each finetuned policy in three synthetic environment types and in all three splat environments. Success rate is pooled across velocities and terrain difficulty. Across all three models and terrains, we see that finetuning on our splat environments almost always results in a higher success rate than finetuning on procedurally generated environments. The success rate of the best and second-best GaussGym finetunes, synthetic and RGB on \textit{hayley} respectively, is within the margin of error. HitW trained on synthetic environments is the second-best policy but the best splat-finetune's success rate is outside its margin of error.

Finetuning on one splat-based environment consistently transfers to unseen splat-based environments. Policies finetuned on \textit{physics} consistently beat baseline and synthetic finetunes on unseen splats \textit{hayley} and \textit{commerce}. The same holds for policies finetuned on \textit{hayley}.
We attribute this to a combination of reduced domain shift between splat environments and the accurate terrain tagging in our environments. Further, and surprisingly, policies finetuned on splats outperform policies finetuned on synthetic environments on the very same environments. This suggests that finetuning in splat environments results in policies that are more robust in general. 

\begin{figure}[]
  \centering
  \includegraphics[width=\columnwidth]{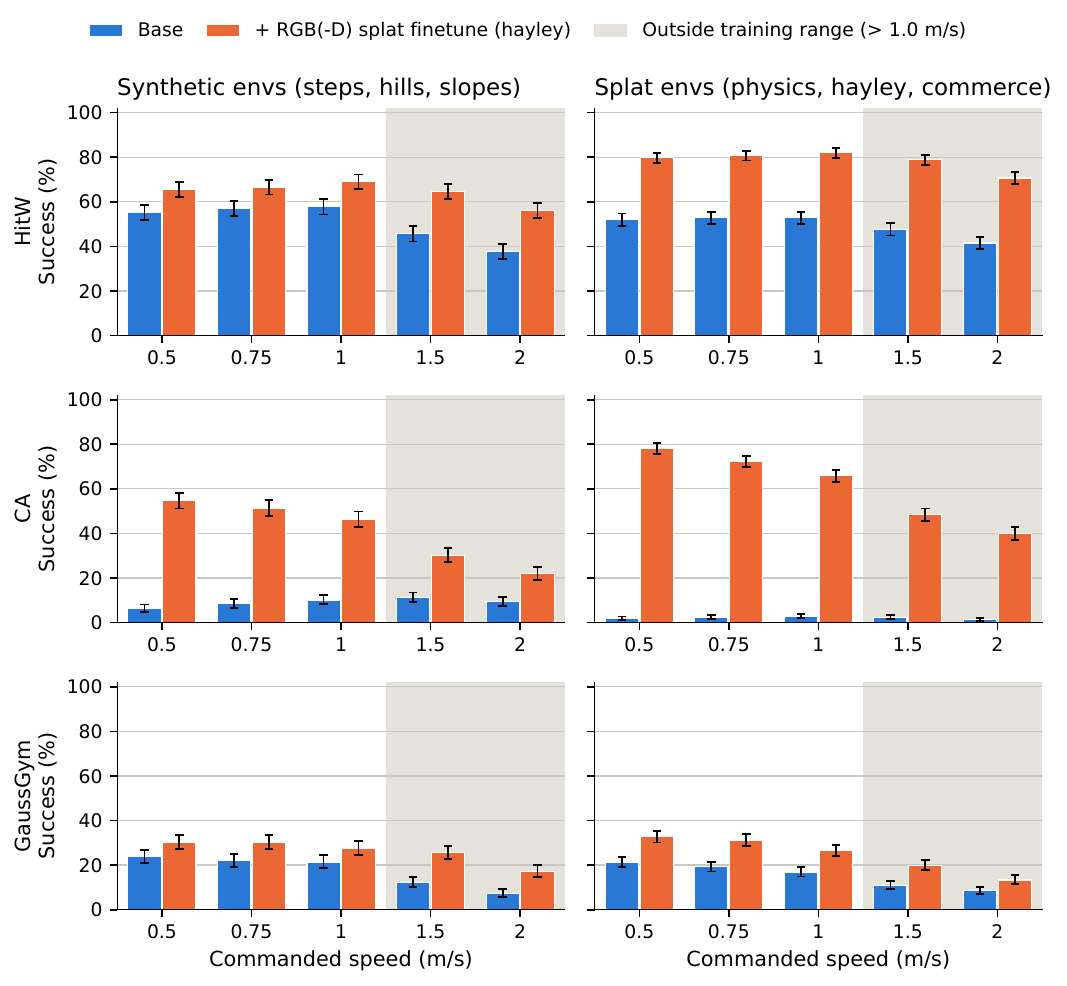}
  \caption{\textbf{Success rate} (\%) $\uparrow$ for policies \textcolor{barblue}{\textbf{before}} and \textcolor{barorange}{\textbf{after}} finetuning on \textit{hayley} across environment type and command velocity.
  Error bars represent a $95\%$ confidence interval, $N=800$ for synthetic environments, $N=1200$ for splats.
  }
  \label{fig:succes_rate_vs_velocity}
\end{figure}

Interestingly, adding RGB as a modality does not seem to help success rate. Neither depth-only nor RGB-D splat finetuned policies on \textit{physics} is consistently better than the other. Finetuned policies that use RGB information still consistently beat base policies and those finetuned on synthetic environments. However, this demonstrates that adding RGB information as a modality does not result in catastrophic forgetting. 
The choice of splat environment also affects performance. Policies trained on the \textit{hayley} environment are the best-performing policies in 15 out of 18 comparisons in Tab. \ref{tab:sim2sim_results}. \textit{hayley} features a larger distribution of terrain and geometry than \textit{physics} and more diversity during training results in more robust policies.
Fig. \ref{fig:succes_rate_vs_velocity} plots success rate against velocity, evaluated for the base policy and the RGB-D finetune on \textit{hayley}. Note that finetuning on splat environments results in higher success rates even with out-of-distribution command velocities.

\begin{figure}[]
  \centering
  \includegraphics[width=\columnwidth]{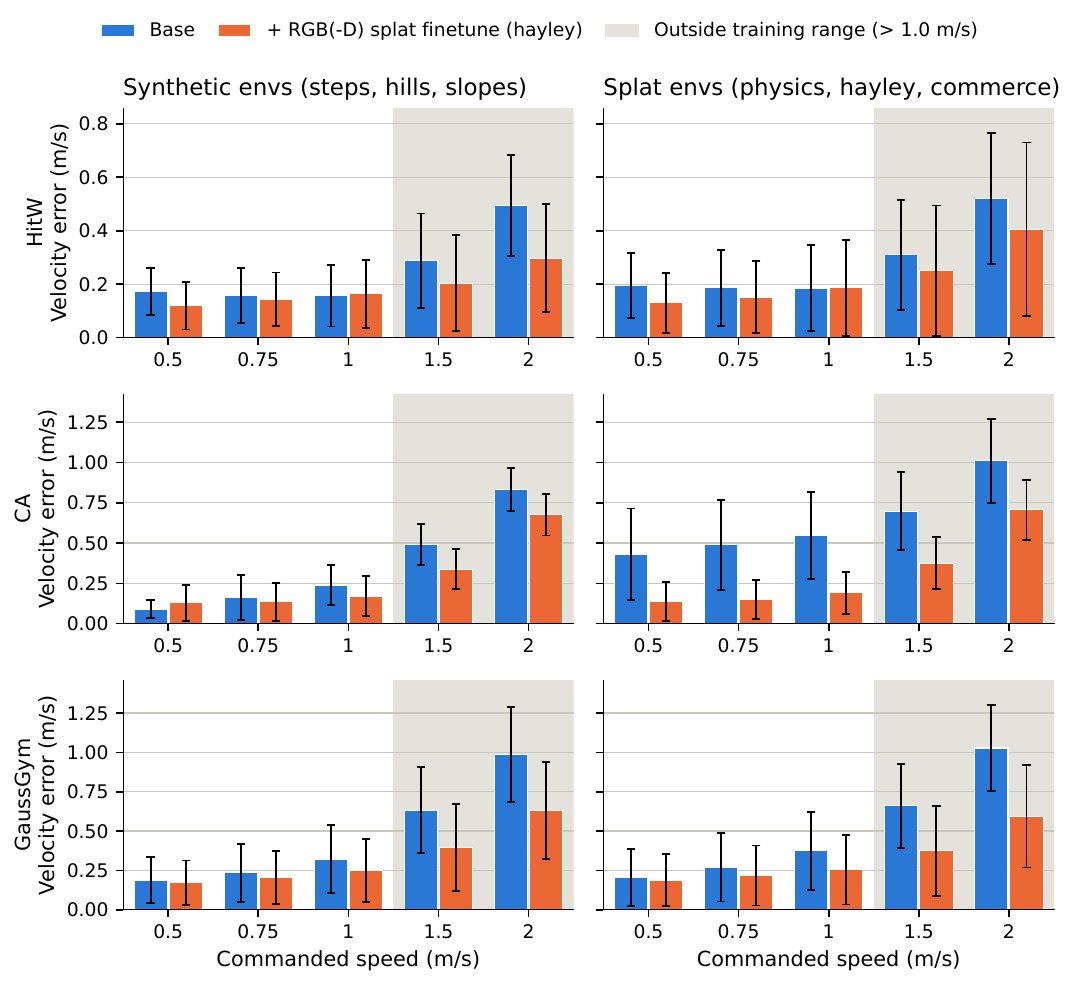}
  \caption{\textbf{RMSE velocity tracking error} ($\text{ms}^{-1}) \downarrow$ for policies \textcolor{barblue}{\textbf{before}} and \textcolor{barorange}{\textbf{after}} finetuning on \textit{hayley} across environment type and command velocity. $N=800$ for synthetic, $N=1200$ for splats.
  }
  \label{fig:velocity_tracking_vs_velocity}
\end{figure}

\noindent\textbf{Velocity tracking:} Fig. \ref{fig:velocity_tracking_vs_velocity}
shows RMSE velocity tracking error on successful episodes outside the initial $1\ \text{ms}^{-2}$ acceleration. Highly variable geometry and friction increase the standard deviation of velocity tracking error, particularly in splat environments. Across all 3 methods, the splat finetuned velocity tracking error remains almost identical to the base policies' velocity tracking error with the exception of CA on splat environments where the finetuned policy has a noticeably lower error.
The mean velocity tracking error of splat finetuned policies degrades slower than that of base policies at out-of-distribution velocities but error bars still overlap.

\begin{figure*}[t]
  \centering
  \includegraphics[width=\linewidth]{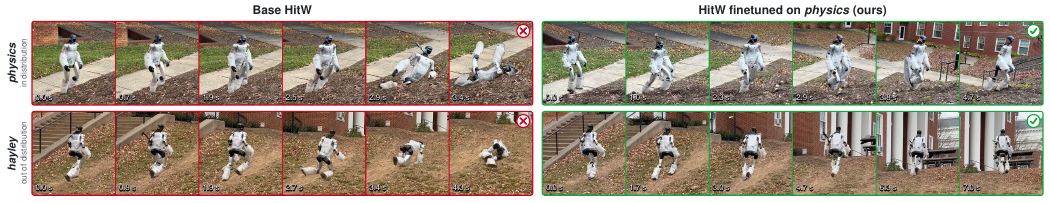}
  
  \caption{\textbf{Real-world deployment} of base HitW and HitW finetuned on \textit{physics} on a Unitree G1 on \textit{physics} and \textit{hayley}.}
  \label{fig:real_deployment_demo}
\end{figure*}

\subsection{RGB-based Learned Behavior}

We demonstrate that RGB information and a simple reward term can be used to induce behavior that requires terrain information in locomotion policies and exhibits emergent obstacle avoidance with no explicit navigation policy. Specifically, we finetune a base HitW policy on \textit{physics} to avoid stepping onto grass. We also repeat this for piles of leaves, captured as Gaussian splats without meshes for depth. Leaf pile locations are randomized every $50$ episodes in training. We refer to these finetunes as $\texttt{avoid\_grass}$ and $\texttt{avoid\_leaves}$. These behaviors are useful tasks in their own right: one may want to avoid stepping on wet grass or on leaves that might obscure dangerous terrain.

During training, a raycaster scans points in a $5\times5$ grid over a $0.49\,\text{m}^2$ area in front of the humanoid and records the material ID of the face each ray intersects. Each timestep, the policy receives a penalty term defined as:
$$c_t = \frac{w}{25}\sum_{i,j} \mathds{1}(m_{ij} == m_{avoid})$$
where $m_{avoid}$ represents the ID of the material to be avoided and $w$ is a scalar weight set to $-10$ for the avoid grass policy and to $-30$ for avoid leaves. We showcase this learned behavior by sampling a path on a splat not seen in training, \textit{commerce}, that intersects multiple patches of grass and place piles of leaves along it. The checkpoints receive a velocity command of $1.0\text{ms}^{-1}$ and the same yaw control strategy as in training. Input commands are not aware of terrain in any way. We repeat this 10 times per run.

\begin{figure}[t]
  \centering
  \includegraphics[width=\columnwidth]{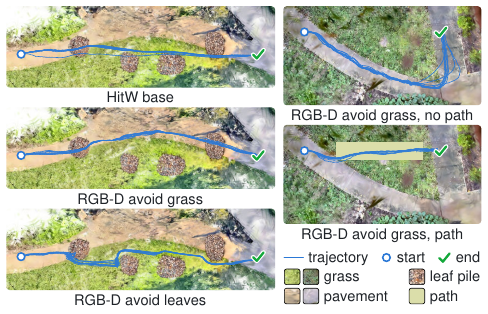}
  \caption{\textbf{Trajectories taken by avoiding policies} when grass is hidden from sight.}
  \label{fig:avoid_routes}
\end{figure}

Policies finetuned in these settings exhibit emergent behavior demonstrated in Fig. \ref{fig:avoid_routes}. If given a velocity command that would take the humanoid onto grass, the $\texttt{avoid\_grass}$ policy first attempts to sidestep it while maintaining heading and refuses to step onto it as much as possible. While the base HitW policy navigates directly to the goal, ignoring all terrain under it, $\texttt{avoid\_grass}$ never steps on grass and uses the pavement to reach the end, ignoring leaves. On the other hand $\texttt{avoid\_leaves}$ ignores grass but curves around piles of leaves. 

Since the policies never step onto terrain, leaves have no mesh for depth they must depend on RGB information to sense terrain material. The \textit{commerce} environment was not seen during training so memorizing material locations is impossible. To further confirm this, we test $\texttt{avoid\_grass}$ on \textit{physics}, a splat it has seen in training, with and without a flat, yellow path that acts as a shortcut between start and goal points, and obscures the grass under it. $\texttt{avoid\_grass}$ successfully avoids grass with no path, but uses the shortcut when available. It avoids grass until it can step onto the path's corner, and only steps onto grass at the end when it cannot avoid it. 

\subsection{Real Robot Experiments}

We deploy base HitW and HitW finetuned on \textit{physics} in the real world on a Unitree G1-EDU 29DoF. We compare both policies in the environments \textit{physics} and \textit{hayley} were generated from. 
Both policies start at the same starting points and receive the same command velocity of $1.0\text{ms}^{-1}$. In our tests, the finetuned policy is much more robust to slippery terrain, to irregular geometry and is much less likely to fall.
Figure \ref{fig:real_deployment_demo} demonstrates the finetuned policy in action.

\section{Conclusion, Limitations, and Future Work}
\label{sec:conclusion}

In this work, we present SplatSlopes, a Real2Sim2Real Gaussian-splatting-based terrain-aware, humanoid locomotion environment generation pipeline, demonstrate its effectiveness through finetuning checkpoints from various locomotion policies through an average increase in success rate of 23 percentage points, make a case for the utility of RGB information locomotion and validate our results on a real robot in real versions of seen and unseen environments.

Our work has some limitations.
TSDF meshing tends to smooth over meshes: thin obstacles and sharp edges are blurry and poorly represented. Gaussian splats are static and cannot represent shadows easily. Meshes are rigid and learning on deformable meshes is an open problem.

Future directions include better meshing \cite{guédon2023sugar, 2dgs}, teaching running gaits that anticipate terrain, higher-level reasoning and compositing multiple splats in single scenes.

\section*{LLM Usage Statement}
\label{sec:llm_usage_statement}

\textit{\ul{No LLM or AI} was used to \ul{write} OR \ul{edit text}, OR to prepare \ul{ideas}, \ul{hypotheses} and \ul{conclusions}.} During the development of this work, the authors of this work used Anthropic's Claude Opus 5.5 and Fable 5.2 in the following ways:
\begin{itemize}
    \item Assist in literature review and answering questions about these papers.
    \item Interactively write, edit, and debug code, including experiment execution, environment generation, monitoring, logging, and debugging. 
    \item Assist with figure generation, specifically automating rendering splats, projecting trajectories onto splats, plot graphs and arrange source images into pipelines.
\end{itemize}

\section*{Acknowledgements}
Research supported by the NVIDIA Academic Grant Program using IsaacSim, IsaacLab and NVIDIA RTX Pro 6000 Blackwell GPUs.

{
    \small
    \bibliographystyle{ieeetr}
    \bibliography{main}
}

\appendix
\clearpage
\renewcommand{\thesection}{\Alph{section}}
\renewcommand{\thesubsection}{\Alph{section}.\arabic{subsection}}

\begin{flushleft}
\huge\bfseries Appendix
\end{flushleft}

\section{Environment details}

This section contains details about the synthetic and splat environments used in this work. 

\subsection{Synthetic environments}
All synthetic environments are composed of a flat $6\text{m}$ long runway connected to a $35\text{m}$ test section containing the actual terrain. The humanoid is spawned on the runway and must navigate to the end of the test section. 

\textit{Steps} consists of a series of $1\text{m}$ by $1\text{m}$ tiles at different heights with vertical walls connecting them. Step heights are sampled from a normal distribution with mean $0\text{cm}$ and a variance $\sigma \in \{5, 8, 10, 12, 15, 25\}\text{cm}$. 
\textit{Hills} is a smooth plane generated by fractal Perlin noise. First, each environment is generated with 3 octaves of Perlin noise at $8, 4 \text{ and } 2\text{m}$ of amplitude. The generated terrain is then transformed so that the mean height of the mesh is at $0\text{cm}$ and the standard deviation of its height is $\sigma \in \{5, 15, 25, 35, 45\}\text{cm}$. \textit{Slopes} consists of a plane inclined at $\theta \in \{0, 10, 20, 30, 35\}$ degrees. Terrain heights close to the runway are blended to zero in \textit{Slopes} and \textit{Hills}. 

Tiles in \textit{Hills} and \textit{Steps} are assigned friction values in a checkerboard pattern of $1\text{m}$ by $1\text{m}$ tiles with static and dynamic coefficients of friction alternating between $1.0$ and $\mu \in \{1.0, 0.7, 0.5, 0.3, 0.2\}$.

Fig. \ref{fig:overhead_synthetic} illustrates the same environment at different difficulty levels. False color is used to illustrate the terrain distribution. When testing policies that take in RGB information, patches are colored according to the splat the policy was trained on.

\subsection{Splat environments}

Splat environment meshes are given static and dynamic coefficients of friction according to Table \ref{tab:materials}. 
Fig. \ref{fig:overhead_splat} contains top-down views of the three splat environments used in this work. \textit{physics} comprises a grass courtyard with a tree surrounded by mulch and an X-shaped pavement partitioning it into four. The courtyard is connected to a raised street by a $25$-degree slope where one side is mulch and the other is dirt and grass. A pavement slope separates both halves.
\textit{hayley} contains a large, curving grass hill dotted with trees and ringed by pavement. The sides of the hill contain patches of mulch, packed earth and dirt. The pavement to the north drops off to another out-of-bounds level via a grass slope. 
\textit{commerce} features a winding pavement path next to a layered field of grass with scattered patches of dirt. Each layer in this field is connected by slopes of varying inclines.

\begin{table}
\centering
\small
\begin{tabular}{@{}lr@{}}
  \toprule
  Terrain & $\mu$ \\
  \midrule     
  Pavement     & 1.0 \\
  Packed earth & 0.8 \\
  Grass        & 0.5 \\
  Dirt         & 0.5 \\
  Mulch        & 0.3 \\ 
  Out of bounds$^{*}$ & 1.0 \\
  \bottomrule
\end{tabular}
\caption{Terrain materials and their friction coefficients $\mu$ (static and dynamic).
$^{*}$\ Default value for walls, trees, out-of-bounds ground etc.}
\label{tab:materials}
\end{table}

\begin{figure}
  \centering
  \includegraphics[width=\columnwidth]{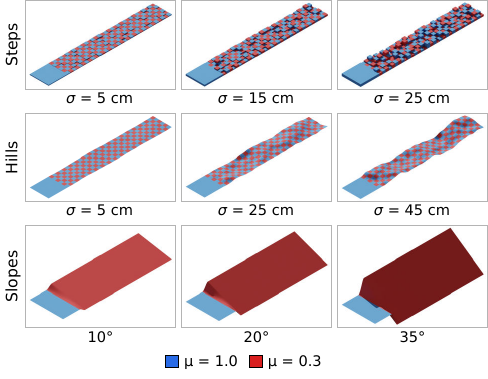}
  \caption{\textbf{Overhead views of synthetic environments}: \textit{Steps}, \textit{Hills} and \textit{Slopes} pictured at varying difficulty levels.}
  \label{fig:synthetic_overhead}
\end{figure}

\begin{figure}
  \centering
  \includegraphics[width=\columnwidth]{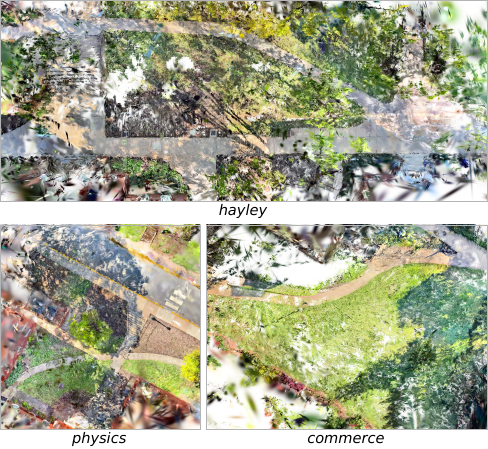}
  \caption{\textbf{Overhead views of splat environments}: \textit{physics}, \textit{hayley} and \textit{commerce}.}
  \label{fig:splat_overhead}
\end{figure}

\section{Modality expansion}
When adding a new modality to a policy we use a CNN-based encoder and expand the linear layer decoder. Our encoder uses two convolutions of kernel size $3$ with a stride and pad of $1$, max-pool of size $2$ and a ReLU layer between them. The convolutions have enough channels for 8 frames of history, 24 channels for RGB and 8 for depth. History frames are chosen similar to Hiking in the Wild. The output is flattened and processed by linear layers of size $[256, 256, 128]$ with ReLU layers between them. The first layer of the action decoder is expanded by $128$ to accommodate this embedding.  These additions are made to both actor and critic. Policies trained with only proprioception are given two of these encoders for RGB and depth.

\section{Additional quantitative results}

Tables \ref{tab:sim2sim_speed_synthetic} and \ref{tab:sim2sim_speed_splat} compare success rates for each model against commanded velocity for synthetic and splat environments respectively. Command velocities range from $0.5$ m/s to $2.0$ m/s and speeds above $1.0$ m/s are out of training range. Each cell represents the success rate of the model across all episodes aggregated across difficulty level, if applicable. The trends as noted in the main paper hold. Policies finetuned on splat environments beat baseline policies and those finetuned on synthetic terrain on all splat-based environments and almost all synthetic environments. 

\begin{figure*}[t]
  \centering
  \includegraphics[width=\textwidth]{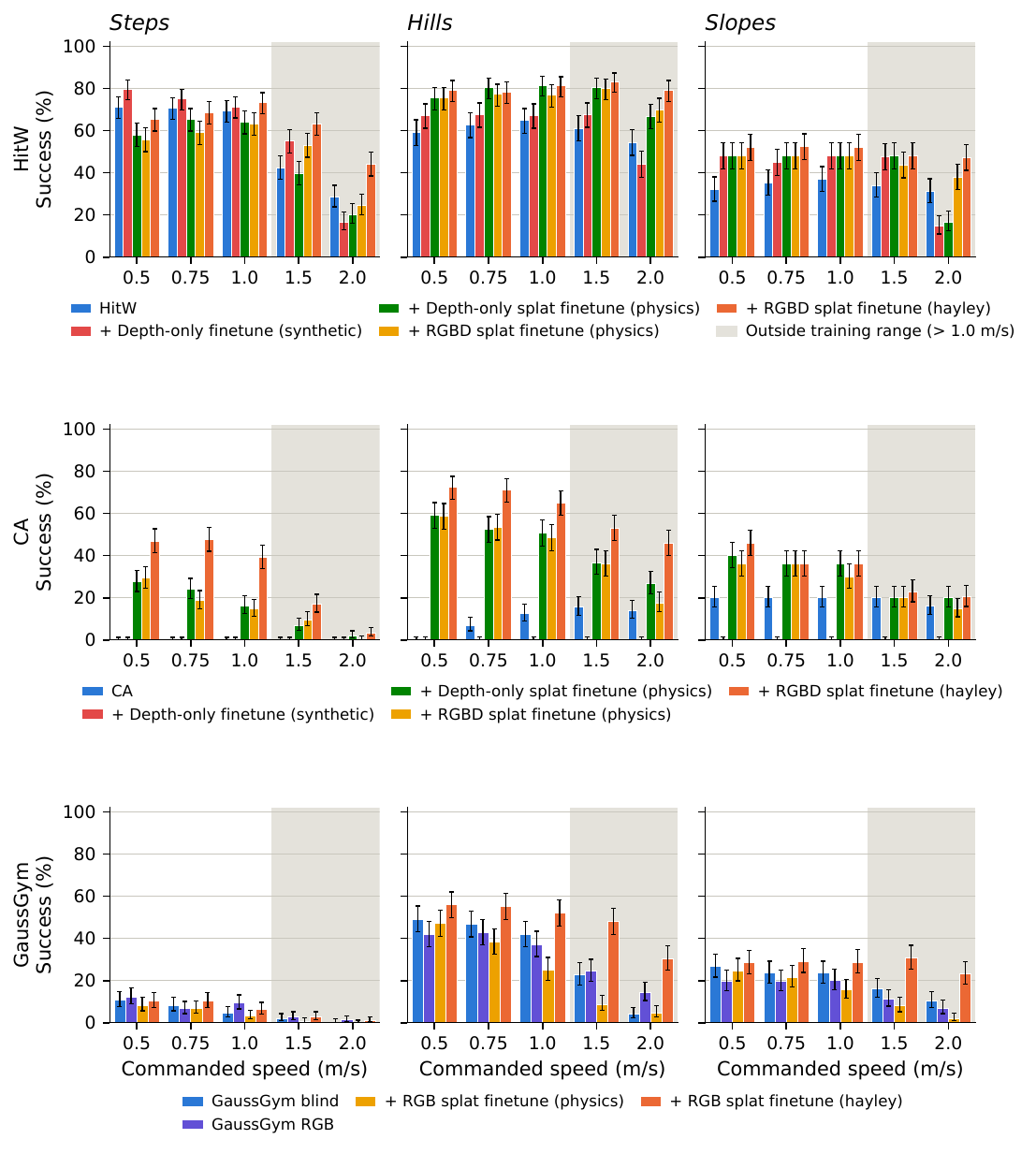}
  \caption{\textbf{Success rate} (\%) $\uparrow$ of the \textcolor{barblue}{\textbf{base}} policy and each finetuned variant: \textcolor{barred}{\textbf{Depth-only (synthetic)}}, \textcolor{bargreen}{\textbf{Depth-only (physics)}}, \textcolor{baryellow}{\textbf{ RGB-D (physics)}} and \textcolor{barorange}{\textbf{RGB-D (hayley)}} on three synthetic terrains: \textit{Steps}, \textit{Hills} and \textit{Slopes}. \textcolor{barviolet}{\textbf{GaussGym RGB}} is the original GaussGym checkpoint with RGB and proprioceptive input
  that is finetuned on splat environments for our two finetuned policies.}
  \label{fig:suppl_success_synthetic}
\end{figure*}

\begin{figure*}[t]
  \centering
  \includegraphics[width=\textwidth]{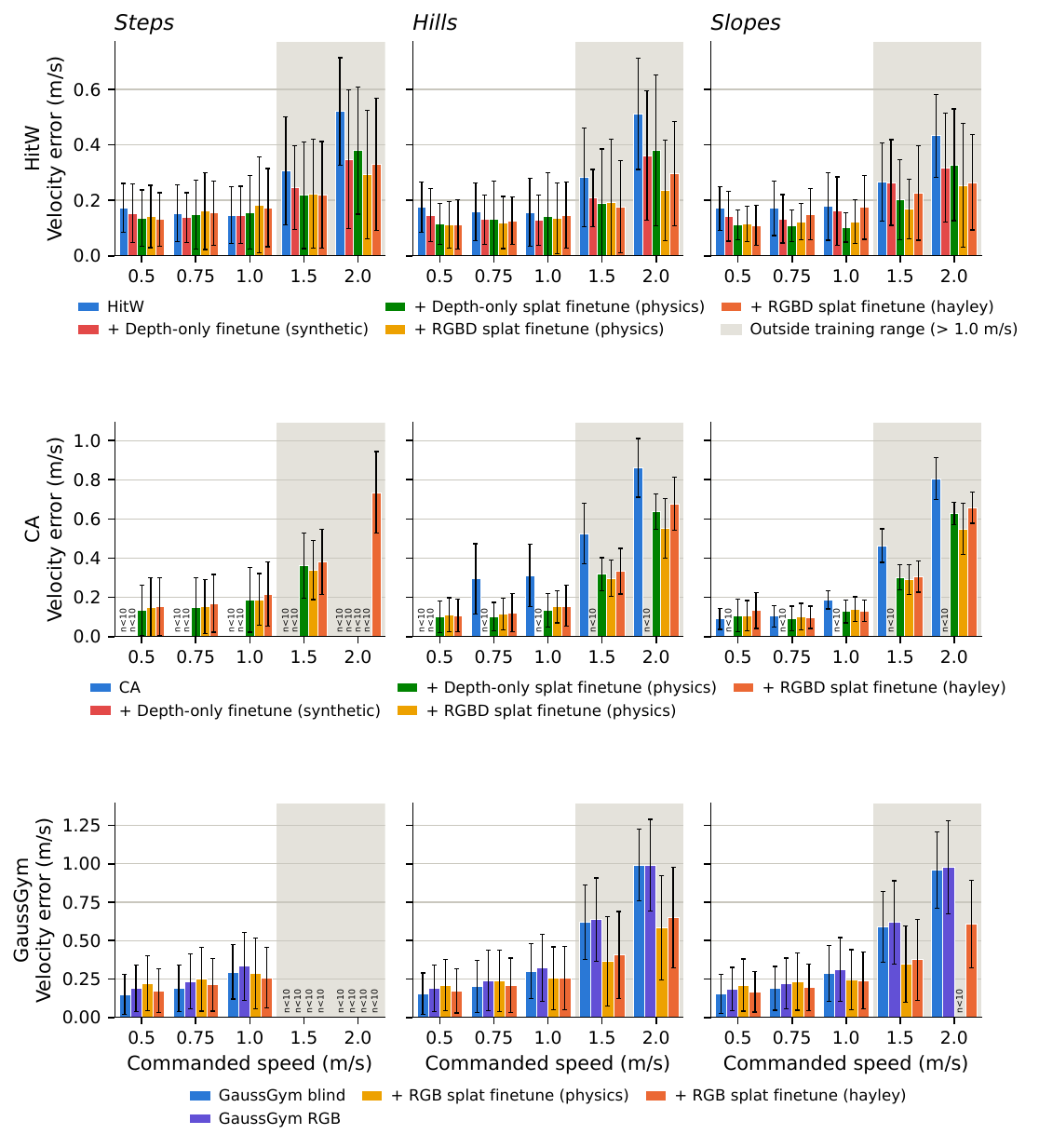}
  \caption{\textbf{Velocity tracking error} $\downarrow$ of the \textcolor{barblue}{\textbf{base}} policy and each finetuned variant: \textcolor{barred}{\textbf{Depth-only (synthetic)}}, \textcolor{bargreen}{\textbf{Depth-only (physics)}}, \textcolor{baryellow}{\textbf{ RGB-D (physics)}} and \textcolor{barorange}{\textbf{RGB-D (hayley)}} on three synthetic terrains: \textit{Steps}, \textit{Hills} and \textit{Slopes}. \textcolor{barviolet}{\textbf{GaussGym RGB}} is the original GaussGym checkpoint with RGB and proprioceptive input
  that is finetuned on splat environments for our two finetuned policies.}
  \label{fig:suppl_vel_rmse_synthetic}
\end{figure*}

\begin{figure*}[t]
  \centering
  \includegraphics[width=\textwidth]{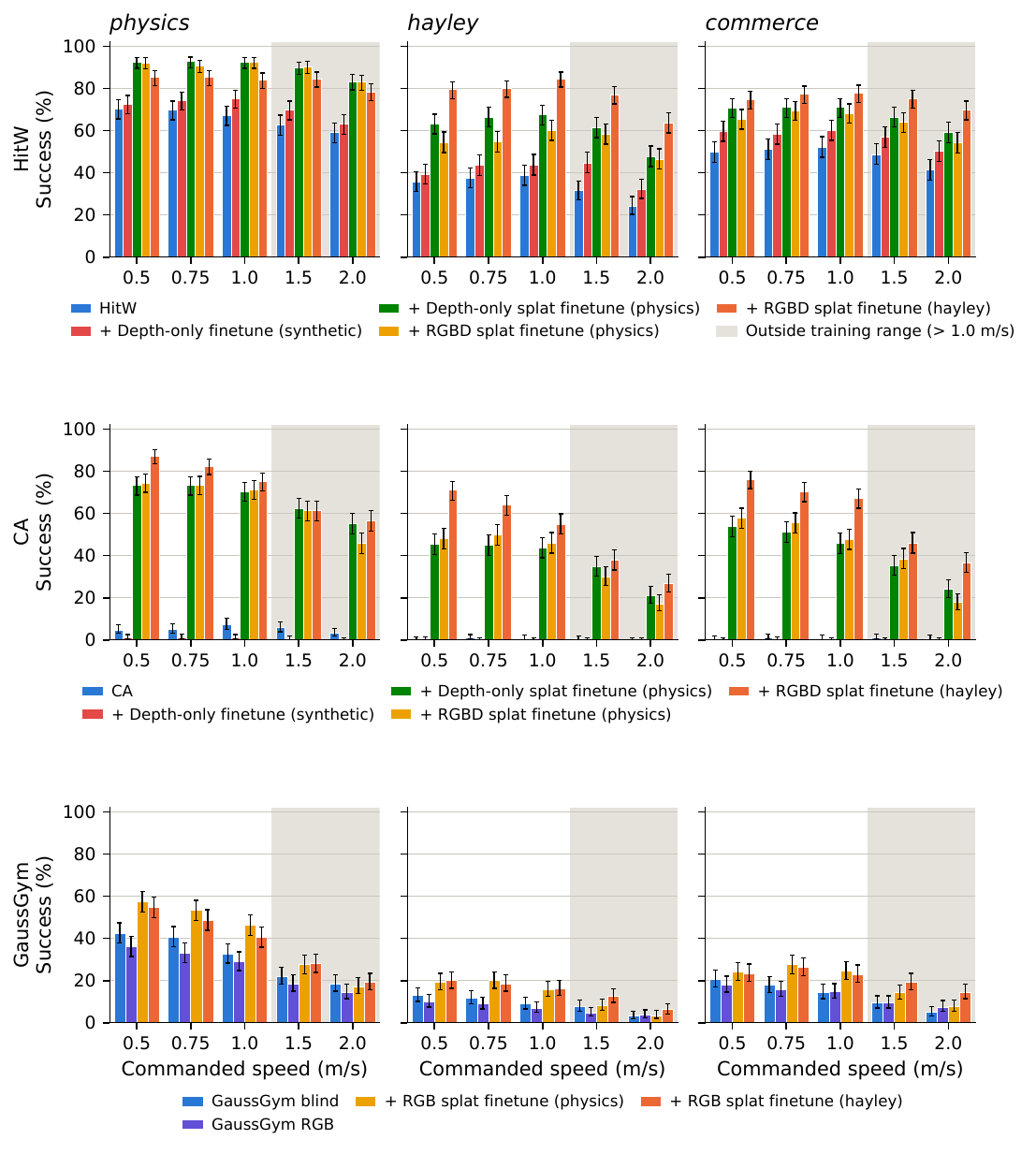}
  \caption{\textbf{Success rate} (\%) $\uparrow$ of the \textcolor{barblue}{\textbf{base}} policy and each finetuned variant: \textcolor{barred}{\textbf{Depth-only (synthetic)}}, \textcolor{bargreen}{\textbf{Depth-only (physics)}}, \textcolor{baryellow}{\textbf{ RGB-D (physics)}} and \textcolor{barorange}{\textbf{RGB-D (hayley)}} on three splat environments: \textit{physics}, \textit{hayley} and \textit{commerce}. \textcolor{barviolet}{\textbf{GaussGym RGB}} is the original GaussGym checkpoint with RGB and proprioceptive input
  that is finetuned on splat environments for our two finetuned policies.}
  \label{fig:suppl_success_splat}
\end{figure*}

\begin{figure*}[t]
  \centering
  \includegraphics[width=\textwidth]{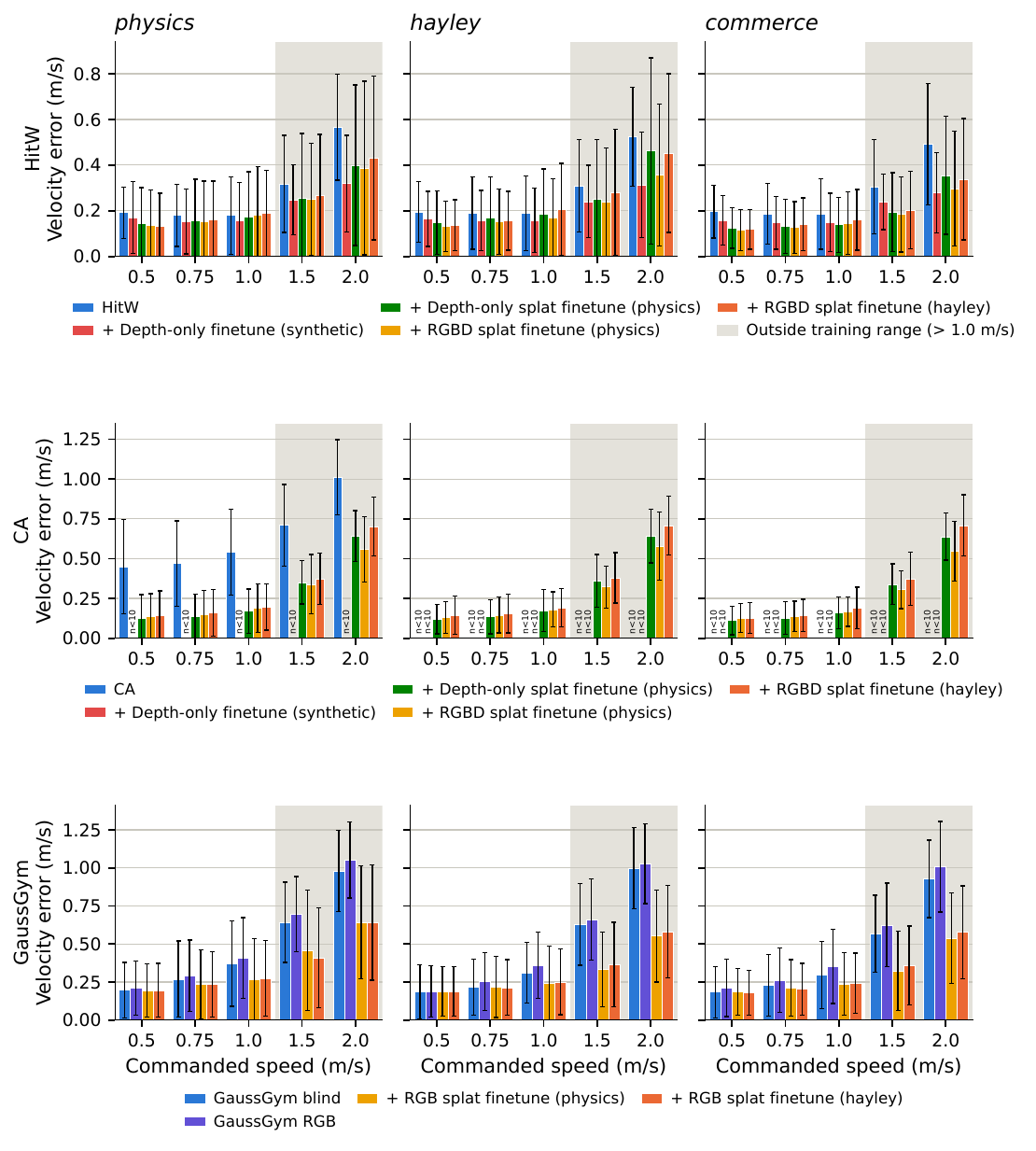}
  \caption{\textbf{Velocity tracking error} $\downarrow$ of the \textcolor{barblue}{\textbf{base}} policy and each finetuned variant: \textcolor{barred}{\textbf{Depth-only (synthetic)}}, \textcolor{bargreen}{\textbf{Depth-only (physics)}}, \textcolor{baryellow}{\textbf{ RGB-D (physics)}} and \textcolor{barorange}{\textbf{RGB-D (hayley)}} on three splat environments: \textit{physics}, \textit{hayley} and \textit{commerce}. \textcolor{barviolet}{\textbf{GaussGym RGB}} is the original GaussGym checkpoint with RGB and proprioceptive input
  that is finetuned on splat environments for our two finetuned policies.}
  \label{fig:suppl_vel_rmse_splat}
\end{figure*}

Fig. \ref{fig:suppl_success_synthetic} and Fig. \ref{fig:suppl_success_splat} visualize policy success rate over synthetic and splat environments respectively. Out-of-distribution velocities are marked in grey. Fig. \ref{fig:suppl_vel_rmse_synthetic} and Fig. \ref{fig:suppl_vel_rmse_splat} visualize RMSE velocity tracking error over the same trials.

\begin{table}
  \centering
  \scriptsize
  \setlength{\tabcolsep}{3pt}
  \renewcommand{\arraystretch}{1.1}
  \begin{tabular*}{\columnwidth}{@{}l@{\extracolsep{\fill}}lccc@{}}
    \toprule
    Checkpoint & Humanoid & Proprio & Depth & RGB \\
    \midrule
    HitW \cite{zhu2026hiking}
      & \multirow{5}{*}{G1 (29-DoF)} & \cmark & \cmark & \xmark \\
    HitW \cite{zhu2026hiking} + Depth-only finetune (\textit{synthetic})
      & & \cmark & \cmark & \xmark \\
    HitW \cite{zhu2026hiking} + Depth-only  finetune (\textit{physics})
      & & \cmark & \cmark & \xmark \\
    HitW \cite{zhu2026hiking} + RGB-D  finetune (\textit{physics})
      & & \cmark & \cmark & \cmark \\
    HitW \cite{zhu2026hiking} + RGB-D  finetune (\textit{hayley})
      & & \cmark & \cmark & \cmark \\
    \midrule
    CA \cite{olkin2026chasingautonomy}
      & \multirow{6}{*}{G1 (21-DoF)} & \cmark & \xmark & \xmark \\
    CA \cite{olkin2026chasingautonomy} + Depth-only finetune (\textit{synthetic})
      & & \cmark & \cmark & \xmark \\
    CA \cite{olkin2026chasingautonomy} + Depth-only finetune (\textit{physics})
      & & \cmark & \cmark & \xmark \\
    CA \cite{olkin2026chasingautonomy} + RGB-D finetune (\textit{physics})
      & & \cmark & \cmark & \cmark \\
    CA \cite{olkin2026chasingautonomy} + RGB-D finetune (\textit{hayley})
      & & \cmark & \cmark & \cmark \\
    \midrule
    GaussGym \cite{escontrela2025gaussgym} blind
      & \multirow{4}{*}{T1} & \cmark & \xmark & \xmark \\
    GaussGym \cite{escontrela2025gaussgym} RGB
      & & \cmark & \xmark & \cmark \\
    GaussGym \cite{escontrela2025gaussgym} RGB +  finetune (\textit{physics})
      & & \cmark & \xmark & \cmark \\
    GaussGym \cite{escontrela2025gaussgym} RGB +  finetune (\textit{hayley})
      & & \cmark & \xmark & \cmark \\
    \bottomrule
  \end{tabular*}
  \caption{Input modalities and humanoid platform for each evaluated checkpoint.}
  \label{tab:baseline_specs}
\end{table}

\providecommand{\srcip}[2]{#1\,{\tiny #2}}

\begin{sidewaystable*}[p]
  \centering
  \footnotesize
  \setlength{\tabcolsep}{0pt}
  \renewcommand{\arraystretch}{1.15}
  \setlength{\extrarowheight}{8pt}
  \begin{tabular*}{\textwidth}{@{}l@{\extracolsep{\fill}} *{15}{c}@{}}
    \toprule
    Method
      & \multicolumn{5}{c}{\textit{Steps}} & \multicolumn{5}{c}{\textit{Hills}} & \multicolumn{5}{c}{\textit{Slopes}} \\
    \cmidrule(lr){2-6} \cmidrule(lr){7-11} \cmidrule(lr){12-16}
    \multicolumn{1}{r}{\textit{Cmd.\ velocity (m\,s$^{-1}$)}}
      & 0.5 & 0.75 & 1.0 & 1.5 & 2.0 & 0.5 & 0.75 & 1.0 & 1.5 & 2.0 & 0.5 & 0.75 & 1.0 & 1.5 & 2.0 \\
    \midrule

    HitW \cite{zhu2026hiking}
      & \srcip{\underline{71.0}}{$\pm$5.1} & \srcip{\underline{70.7}}{$\pm$5.1} & \srcip{69.3}{$\pm$5.2} & \srcip{42.3}{$\pm$5.6} & \srcip{\underline{28.7}}{$\pm$5.1} & \srcip{59.2}{$\pm$6.0} & \srcip{62.8}{$\pm$5.9} & \srcip{64.8}{$\pm$5.9} & \srcip{61.2}{$\pm$6.0} & \srcip{54.4}{$\pm$6.1} & \srcip{32.0}{$\pm$5.7} & \srcip{35.2}{$\pm$5.9} & \srcip{36.8}{$\pm$5.9} & \srcip{34.0}{$\pm$5.8} & \srcip{31.2}{$\pm$5.7} \\
    {\setlength{\extrarowheight}{0pt}\begin{tabular}[c]{@{}l@{}}HitW \cite{zhu2026hiking} +\\ \quad Depth-only finetune (\textit{synthetic})\end{tabular}}
      & \srcip{\textbf{79.7}}{$\pm$4.5} & \srcip{\textbf{75.0}}{$\pm$4.9} & \srcip{\underline{71.3}}{$\pm$5.1} & \srcip{\underline{55.0}}{$\pm$5.6} & \srcip{16.7}{$\pm$4.2} & \srcip{67.2}{$\pm$5.8} & \srcip{67.6}{$\pm$5.8} & \srcip{67.2}{$\pm$5.8} & \srcip{67.6}{$\pm$5.8} & \srcip{44.0}{$\pm$6.1} & \srcip{\underline{48.0}}{$\pm$6.1} & \srcip{44.8}{$\pm$6.1} & \srcip{\underline{48.0}}{$\pm$6.1} & \srcip{\underline{47.6}}{$\pm$6.1} & \srcip{14.8}{$\pm$4.4} \\
    {\setlength{\extrarowheight}{0pt}\begin{tabular}[c]{@{}l@{}}HitW \cite{zhu2026hiking} +\\ \quad Depth-only splat finetune (\textit{physics})\end{tabular}}
      & \srcip{58.0}{$\pm$5.6} & \srcip{65.3}{$\pm$5.4} & \srcip{64.0}{$\pm$5.4} & \srcip{39.7}{$\pm$5.5} & \srcip{20.3}{$\pm$4.5} & \srcip{\underline{75.6}}{$\pm$5.3} & \srcip{\textbf{80.4}}{$\pm$4.9} & \srcip{\textbf{81.6}}{$\pm$4.8} & \srcip{\underline{80.4}}{$\pm$4.9} & \srcip{66.8}{$\pm$5.8} & \srcip{\underline{48.0}}{$\pm$6.1} & \srcip{\underline{48.0}}{$\pm$6.1} & \srcip{\underline{48.0}}{$\pm$6.1} & \srcip{\textbf{48.0}}{$\pm$6.1} & \srcip{16.8}{$\pm$4.6} \\
    {\setlength{\extrarowheight}{0pt}\begin{tabular}[c]{@{}l@{}}HitW \cite{zhu2026hiking} +\\ \quad RGB-D splat finetune (\textit{physics})\end{tabular}}
      & \srcip{55.7}{$\pm$5.6} & \srcip{59.0}{$\pm$5.5} & \srcip{63.3}{$\pm$5.4} & \srcip{53.0}{$\pm$5.6} & \srcip{24.7}{$\pm$4.9} & \srcip{\underline{75.6}}{$\pm$5.3} & \srcip{77.2}{$\pm$5.2} & \srcip{76.8}{$\pm$5.2} & \srcip{80.0}{$\pm$4.9} & \srcip{\underline{70.0}}{$\pm$5.6} & \srcip{\underline{48.0}}{$\pm$6.1} & \srcip{\underline{48.0}}{$\pm$6.1} & \srcip{\underline{48.0}}{$\pm$6.1} & \srcip{43.6}{$\pm$6.1} & \srcip{\underline{38.0}}{$\pm$6.0} \\
    {\setlength{\extrarowheight}{0pt}\begin{tabular}[c]{@{}l@{}}HitW \cite{zhu2026hiking} +\\ \quad RGB-D splat finetune (\textit{hayley})\end{tabular}}
      & \srcip{65.3}{$\pm$5.4} & \srcip{68.7}{$\pm$5.2} & \srcip{\textbf{73.3}}{$\pm$5.0} & \srcip{\textbf{63.3}}{$\pm$5.4} & \srcip{\textbf{44.0}}{$\pm$5.6} & \srcip{\textbf{79.2}}{$\pm$5.0} & \srcip{\underline{78.4}}{$\pm$5.1} & \srcip{\underline{81.2}}{$\pm$4.8} & \srcip{\textbf{83.2}}{$\pm$4.6} & \srcip{\textbf{79.2}}{$\pm$5.0} & \srcip{\textbf{52.0}}{$\pm$6.1} & \srcip{\textbf{52.4}}{$\pm$6.1} & \srcip{\textbf{52.0}}{$\pm$6.1} & \srcip{\textbf{48.0}}{$\pm$6.1} & \srcip{\textbf{47.2}}{$\pm$6.1} \\
    \specialrule{0.6pt}{2pt}{2pt}

    CA \cite{olkin2026chasingautonomy}
      & \srcip{0.0}{$\pm$0.6} & \srcip{0.0}{$\pm$0.6} & \srcip{0.0}{$\pm$0.6} & \srcip{0.0}{$\pm$0.6} & \srcip{0.0}{$\pm$0.6} & \srcip{0.0}{$\pm$0.8} & \srcip{6.8}{$\pm$3.2} & \srcip{12.4}{$\pm$4.1} & \srcip{15.6}{$\pm$4.5} & \srcip{14.0}{$\pm$4.3} & \srcip{20.0}{$\pm$4.9} & \srcip{\underline{20.0}}{$\pm$4.9} & \srcip{20.0}{$\pm$4.9} & \srcip{\underline{20.0}}{$\pm$4.9} & \srcip{16.0}{$\pm$4.5} \\
    {\setlength{\extrarowheight}{0pt}\begin{tabular}[c]{@{}l@{}}CA \cite{olkin2026chasingautonomy} +\\ \quad Depth-only finetune (\textit{synthetic})\end{tabular}}
      & \srcip{0.0}{$\pm$0.6} & \srcip{0.0}{$\pm$0.6} & \srcip{0.0}{$\pm$0.6} & \srcip{0.0}{$\pm$0.6} & \srcip{0.0}{$\pm$0.6} & \srcip{0.0}{$\pm$0.8} & \srcip{0.0}{$\pm$0.8} & \srcip{0.0}{$\pm$0.8} & \srcip{0.0}{$\pm$0.8} & \srcip{0.0}{$\pm$0.8} & \srcip{0.0}{$\pm$0.8} & \srcip{0.0}{$\pm$0.8} & \srcip{0.0}{$\pm$0.8} & \srcip{0.0}{$\pm$0.8} & \srcip{0.0}{$\pm$0.8} \\
    {\setlength{\extrarowheight}{0pt}\begin{tabular}[c]{@{}l@{}}CA \cite{olkin2026chasingautonomy} +\\ \quad Depth-only splat finetune (\textit{physics})\end{tabular}}
      & \srcip{27.7}{$\pm$5.0} & \srcip{\underline{24.0}}{$\pm$4.8} & \srcip{\underline{16.3}}{$\pm$4.2} & \srcip{7.0}{$\pm$2.9} & \srcip{\underline{2.0}}{$\pm$1.7} & \srcip{\underline{59.2}}{$\pm$6.0} & \srcip{52.4}{$\pm$6.1} & \srcip{\underline{50.8}}{$\pm$6.2} & \srcip{\underline{36.8}}{$\pm$5.9} & \srcip{\underline{26.8}}{$\pm$5.5} & \srcip{\underline{40.0}}{$\pm$6.0} & \srcip{\textbf{36.0}}{$\pm$5.9} & \srcip{\textbf{36.0}}{$\pm$5.9} & \srcip{\underline{20.0}}{$\pm$4.9} & \srcip{\underline{20.0}}{$\pm$4.9} \\
    {\setlength{\extrarowheight}{0pt}\begin{tabular}[c]{@{}l@{}}CA \cite{olkin2026chasingautonomy} +\\ \quad RGB-D splat finetune (\textit{physics})\end{tabular}}
      & \srcip{\underline{29.3}}{$\pm$5.1} & \srcip{18.7}{$\pm$4.4} & \srcip{14.7}{$\pm$4.0} & \srcip{\underline{9.7}}{$\pm$3.4} & \srcip{0.3}{$\pm$0.9} & \srcip{58.8}{$\pm$6.1} & \srcip{\underline{53.6}}{$\pm$6.1} & \srcip{48.4}{$\pm$6.1} & \srcip{36.0}{$\pm$5.9} & \srcip{17.6}{$\pm$4.7} & \srcip{36.0}{$\pm$5.9} & \srcip{\textbf{36.0}}{$\pm$5.9} & \srcip{\underline{30.0}}{$\pm$5.6} & \srcip{\underline{20.0}}{$\pm$4.9} & \srcip{14.8}{$\pm$4.4} \\
    {\setlength{\extrarowheight}{0pt}\begin{tabular}[c]{@{}l@{}}CA \cite{olkin2026chasingautonomy} +\\ \quad RGB-D splat finetune (\textit{hayley})\end{tabular}}
      & \srcip{\textbf{47.0}}{$\pm$5.6} & \srcip{\textbf{47.7}}{$\pm$5.6} & \srcip{\textbf{39.3}}{$\pm$5.5} & \srcip{\textbf{17.0}}{$\pm$4.2} & \srcip{\textbf{3.3}}{$\pm$2.1} & \srcip{\textbf{72.4}}{$\pm$5.5} & \srcip{\textbf{71.2}}{$\pm$5.6} & \srcip{\textbf{65.2}}{$\pm$5.9} & \srcip{\textbf{53.2}}{$\pm$6.1} & \srcip{\textbf{46.0}}{$\pm$6.1} & \srcip{\textbf{46.0}}{$\pm$6.1} & \srcip{\textbf{36.0}}{$\pm$5.9} & \srcip{\textbf{36.0}}{$\pm$5.9} & \srcip{\textbf{22.8}}{$\pm$5.2} & \srcip{\textbf{20.4}}{$\pm$5.0} \\
    \specialrule{0.6pt}{2pt}{2pt}

    GaussGym \cite{escontrela2025gaussgym} blind
      & \srcip{\underline{10.7}}{$\pm$3.5} & \srcip{\underline{8.3}}{$\pm$3.2} & \srcip{4.7}{$\pm$2.4} & \srcip{\underline{2.0}}{$\pm$1.7} & \srcip{0.3}{$\pm$0.9} & \srcip{\underline{49.2}}{$\pm$6.2} & \srcip{\underline{46.8}}{$\pm$6.1} & \srcip{\underline{42.0}}{$\pm$6.1} & \srcip{22.8}{$\pm$5.2} & \srcip{4.0}{$\pm$2.5} & \srcip{\underline{26.8}}{$\pm$5.5} & \srcip{\underline{23.6}}{$\pm$5.2} & \srcip{\underline{23.6}}{$\pm$5.2} & \srcip{\underline{16.0}}{$\pm$4.5} & \srcip{\underline{10.4}}{$\pm$3.8} \\
    GaussGym \cite{escontrela2025gaussgym} RGB
      & \srcip{\textbf{12.3}}{$\pm$3.7} & \srcip{6.7}{$\pm$2.9} & \srcip{\textbf{9.3}}{$\pm$3.3} & \srcip{\textbf{2.7}}{$\pm$1.9} & \srcip{\textbf{1.3}}{$\pm$1.4} & \srcip{42.0}{$\pm$6.1} & \srcip{42.8}{$\pm$6.1} & \srcip{37.2}{$\pm$5.9} & \srcip{\underline{24.4}}{$\pm$5.3} & \srcip{\underline{14.4}}{$\pm$4.4} & \srcip{19.6}{$\pm$4.9} & \srcip{19.6}{$\pm$4.9} & \srcip{20.0}{$\pm$4.9} & \srcip{11.2}{$\pm$3.9} & \srcip{6.8}{$\pm$3.2} \\
    {\setlength{\extrarowheight}{0pt}\begin{tabular}[c]{@{}l@{}}GaussGym \cite{escontrela2025gaussgym} +\\ \quad RGB splat finetune (\textit{physics})\end{tabular}}
      & \srcip{8.3}{$\pm$3.2} & \srcip{7.0}{$\pm$2.9} & \srcip{3.3}{$\pm$2.1} & \srcip{0.7}{$\pm$1.1} & \srcip{0.0}{$\pm$0.6} & \srcip{47.2}{$\pm$6.1} & \srcip{38.4}{$\pm$6.0} & \srcip{25.2}{$\pm$5.4} & \srcip{8.8}{$\pm$3.5} & \srcip{4.8}{$\pm$2.7} & \srcip{24.8}{$\pm$5.3} & \srcip{21.6}{$\pm$5.1} & \srcip{15.6}{$\pm$4.5} & \srcip{8.0}{$\pm$3.4} & \srcip{2.0}{$\pm$1.9} \\
    {\setlength{\extrarowheight}{0pt}\begin{tabular}[c]{@{}l@{}}GaussGym \cite{escontrela2025gaussgym} +\\ \quad RGB splat finetune (\textit{hayley})\end{tabular}}
      & \srcip{10.3}{$\pm$3.5} & \srcip{\textbf{10.3}}{$\pm$3.5} & \srcip{\underline{6.3}}{$\pm$2.8} & \srcip{\textbf{2.7}}{$\pm$1.9} & \srcip{\underline{1.0}}{$\pm$1.3} & \srcip{\textbf{56.0}}{$\pm$6.1} & \srcip{\textbf{55.2}}{$\pm$6.1} & \srcip{\textbf{52.0}}{$\pm$6.1} & \srcip{\textbf{48.0}}{$\pm$6.1} & \srcip{\textbf{30.4}}{$\pm$5.7} & \srcip{\textbf{28.4}}{$\pm$5.6} & \srcip{\textbf{29.2}}{$\pm$5.6} & \srcip{\textbf{28.8}}{$\pm$5.6} & \srcip{\textbf{30.8}}{$\pm$5.7} & \srcip{\textbf{23.2}}{$\pm$5.2} \\
    \bottomrule
  \end{tabular*}
  \caption{Success rate (\%, higher is better) on the three synthetic scenes at each commanded velocity (m\,s$^{-1}$; 300 (Steps), 250 (Hills), 250 (Slopes) episodes per cell). Velocities of 1.5 and 2.0\,m\,s$^{-1}$ are outside the training range. Smaller numbers give the half-width of the 95\% Wilson score interval (percentage points). Within each method family, best results are in \textbf{bold} and second best are \underline{underlined}.}
  \label{tab:sim2sim_speed_synthetic}
\end{sidewaystable*}

\begin{sidewaystable*}[p]
  \centering
  \footnotesize
  \setlength{\tabcolsep}{0pt}
  \renewcommand{\arraystretch}{1.15}
  \setlength{\extrarowheight}{8pt}
  \begin{tabular*}{\textwidth}{@{}l@{\extracolsep{\fill}} *{15}{c}@{}}
    \toprule
    Method
      & \multicolumn{5}{c}{\textit{physics}} & \multicolumn{5}{c}{\textit{hayley}} & \multicolumn{5}{c}{\textit{commerce}} \\
    \cmidrule(lr){2-6} \cmidrule(lr){7-11} \cmidrule(lr){12-16}
    \multicolumn{1}{r}{\textit{Cmd.\ velocity (m\,s$^{-1}$)}}
      & 0.5 & 0.75 & 1.0 & 1.5 & 2.0 & 0.5 & 0.75 & 1.0 & 1.5 & 2.0 & 0.5 & 0.75 & 1.0 & 1.5 & 2.0 \\
    \midrule

    HitW \cite{zhu2026hiking}
      & \srcip{70.2}{$\pm$4.5} & \srcip{69.8}{$\pm$4.5} & \srcip{67.2}{$\pm$4.6} & \srcip{62.8}{$\pm$4.7} & \srcip{59.0}{$\pm$4.8} & \srcip{35.8}{$\pm$4.7} & \srcip{37.5}{$\pm$4.7} & \srcip{38.8}{$\pm$4.8} & \srcip{31.5}{$\pm$4.5} & \srcip{24.2}{$\pm$4.2} & \srcip{49.8}{$\pm$4.9} & \srcip{51.0}{$\pm$4.9} & \srcip{52.2}{$\pm$4.9} & \srcip{48.8}{$\pm$4.9} & \srcip{41.2}{$\pm$4.8} \\
    {\setlength{\extrarowheight}{0pt}\begin{tabular}[c]{@{}l@{}}HitW \cite{zhu2026hiking} +\\ \quad Depth-only finetune (\textit{synthetic})\end{tabular}}
      & \srcip{72.5}{$\pm$4.4} & \srcip{74.2}{$\pm$4.3} & \srcip{75.2}{$\pm$4.2} & \srcip{69.8}{$\pm$4.5} & \srcip{63.0}{$\pm$4.7} & \srcip{39.2}{$\pm$4.8} & \srcip{43.5}{$\pm$4.8} & \srcip{43.8}{$\pm$4.8} & \srcip{44.8}{$\pm$4.8} & \srcip{32.2}{$\pm$4.6} & \srcip{59.8}{$\pm$4.8} & \srcip{58.5}{$\pm$4.8} & \srcip{60.2}{$\pm$4.8} & \srcip{57.0}{$\pm$4.8} & \srcip{50.2}{$\pm$4.9} \\
    {\setlength{\extrarowheight}{0pt}\begin{tabular}[c]{@{}l@{}}HitW \cite{zhu2026hiking} +\\ \quad Depth-only splat finetune (\textit{physics})\end{tabular}}
      & \srcip{\textbf{92.5}}{$\pm$2.6} & \srcip{\textbf{92.8}}{$\pm$2.6} & \srcip{\textbf{92.5}}{$\pm$2.6} & \srcip{\underline{90.0}}{$\pm$3.0} & \srcip{\textbf{83.2}}{$\pm$3.7} & \srcip{\underline{63.2}}{$\pm$4.7} & \srcip{\underline{66.5}}{$\pm$4.6} & \srcip{\underline{67.5}}{$\pm$4.6} & \srcip{\underline{61.5}}{$\pm$4.7} & \srcip{\underline{47.8}}{$\pm$4.9} & \srcip{\underline{70.8}}{$\pm$4.4} & \srcip{\underline{71.0}}{$\pm$4.4} & \srcip{\underline{71.0}}{$\pm$4.4} & \srcip{\underline{66.5}}{$\pm$4.6} & \srcip{\underline{59.2}}{$\pm$4.8} \\
    {\setlength{\extrarowheight}{0pt}\begin{tabular}[c]{@{}l@{}}HitW \cite{zhu2026hiking} +\\ \quad RGB-D splat finetune (\textit{physics})\end{tabular}}
      & \srcip{\underline{92.2}}{$\pm$2.6} & \srcip{\underline{90.8}}{$\pm$2.9} & \srcip{\textbf{92.5}}{$\pm$2.6} & \srcip{\textbf{90.2}}{$\pm$2.9} & \srcip{\underline{83.0}}{$\pm$3.7} & \srcip{54.5}{$\pm$4.9} & \srcip{54.8}{$\pm$4.9} & \srcip{60.2}{$\pm$4.8} & \srcip{58.5}{$\pm$4.8} & \srcip{46.5}{$\pm$4.9} & \srcip{65.5}{$\pm$4.6} & \srcip{69.5}{$\pm$4.5} & \srcip{68.2}{$\pm$4.5} & \srcip{64.0}{$\pm$4.7} & \srcip{54.2}{$\pm$4.9} \\
    {\setlength{\extrarowheight}{0pt}\begin{tabular}[c]{@{}l@{}}HitW \cite{zhu2026hiking} +\\ \quad RGB-D splat finetune (\textit{hayley})\end{tabular}}
      & \srcip{85.2}{$\pm$3.5} & \srcip{85.2}{$\pm$3.5} & \srcip{\underline{84.0}}{$\pm$3.6} & \srcip{84.5}{$\pm$3.5} & \srcip{78.5}{$\pm$4.0} & \srcip{\textbf{79.5}}{$\pm$3.9} & \srcip{\textbf{80.0}}{$\pm$3.9} & \srcip{\textbf{84.5}}{$\pm$3.5} & \srcip{\textbf{77.0}}{$\pm$4.1} & \srcip{\textbf{63.8}}{$\pm$4.7} & \srcip{\textbf{74.8}}{$\pm$4.2} & \srcip{\textbf{77.2}}{$\pm$4.1} & \srcip{\textbf{77.8}}{$\pm$4.1} & \srcip{\textbf{75.2}}{$\pm$4.2} & \srcip{\textbf{69.8}}{$\pm$4.5} \\
    \specialrule{0.6pt}{2pt}{2pt}

    CA \cite{olkin2026chasingautonomy}
      & \srcip{4.8}{$\pm$2.1} & \srcip{5.0}{$\pm$2.2} & \srcip{7.2}{$\pm$2.6} & \srcip{5.8}{$\pm$2.3} & \srcip{3.2}{$\pm$1.8} & \srcip{0.2}{$\pm$0.7} & \srcip{1.0}{$\pm$1.1} & \srcip{0.8}{$\pm$1.0} & \srcip{0.5}{$\pm$0.8} & \srcip{0.0}{$\pm$0.5} & \srcip{0.5}{$\pm$0.8} & \srcip{1.2}{$\pm$1.2} & \srcip{0.8}{$\pm$1.0} & \srcip{1.2}{$\pm$1.2} & \srcip{0.8}{$\pm$1.0} \\
    {\setlength{\extrarowheight}{0pt}\begin{tabular}[c]{@{}l@{}}CA \cite{olkin2026chasingautonomy} +\\ \quad Depth-only finetune (\textit{synthetic})\end{tabular}}
      & \srcip{1.0}{$\pm$1.1} & \srcip{1.2}{$\pm$1.2} & \srcip{1.0}{$\pm$1.1} & \srcip{0.5}{$\pm$0.8} & \srcip{0.0}{$\pm$0.5} & \srcip{0.2}{$\pm$0.7} & \srcip{0.0}{$\pm$0.5} & \srcip{0.0}{$\pm$0.5} & \srcip{0.0}{$\pm$0.5} & \srcip{0.0}{$\pm$0.5} & \srcip{0.0}{$\pm$0.5} & \srcip{0.2}{$\pm$0.7} & \srcip{0.0}{$\pm$0.5} & \srcip{0.0}{$\pm$0.5} & \srcip{0.0}{$\pm$0.5} \\
    {\setlength{\extrarowheight}{0pt}\begin{tabular}[c]{@{}l@{}}CA \cite{olkin2026chasingautonomy} +\\ \quad Depth-only splat finetune (\textit{physics})\end{tabular}}
      & \srcip{73.2}{$\pm$4.3} & \srcip{73.2}{$\pm$4.3} & \srcip{70.5}{$\pm$4.5} & \srcip{\textbf{62.5}}{$\pm$4.7} & \srcip{\underline{55.2}}{$\pm$4.8} & \srcip{45.2}{$\pm$4.9} & \srcip{45.0}{$\pm$4.9} & \srcip{43.8}{$\pm$4.8} & \srcip{\underline{34.8}}{$\pm$4.6} & \srcip{\underline{21.0}}{$\pm$4.0} & \srcip{53.8}{$\pm$4.9} & \srcip{51.2}{$\pm$4.9} & \srcip{45.8}{$\pm$4.9} & \srcip{35.2}{$\pm$4.7} & \srcip{\underline{24.0}}{$\pm$4.2} \\
    {\setlength{\extrarowheight}{0pt}\begin{tabular}[c]{@{}l@{}}CA \cite{olkin2026chasingautonomy} +\\ \quad RGB-D splat finetune (\textit{physics})\end{tabular}}
      & \srcip{\underline{74.5}}{$\pm$4.3} & \srcip{\underline{73.5}}{$\pm$4.3} & \srcip{\underline{71.2}}{$\pm$4.4} & \srcip{\underline{61.2}}{$\pm$4.8} & \srcip{45.8}{$\pm$4.9} & \srcip{\underline{48.0}}{$\pm$4.9} & \srcip{\underline{49.8}}{$\pm$4.9} & \srcip{\underline{46.0}}{$\pm$4.9} & \srcip{30.0}{$\pm$4.5} & \srcip{17.2}{$\pm$3.7} & \srcip{\underline{57.8}}{$\pm$4.8} & \srcip{\underline{55.5}}{$\pm$4.8} & \srcip{\underline{47.8}}{$\pm$4.9} & \srcip{\underline{38.5}}{$\pm$4.7} & \srcip{17.8}{$\pm$3.7} \\
    {\setlength{\extrarowheight}{0pt}\begin{tabular}[c]{@{}l@{}}CA \cite{olkin2026chasingautonomy} +\\ \quad RGB-D splat finetune (\textit{hayley})\end{tabular}}
      & \srcip{\textbf{87.2}}{$\pm$3.3} & \srcip{\textbf{82.5}}{$\pm$3.7} & \srcip{\textbf{75.2}}{$\pm$4.2} & \srcip{\underline{61.2}}{$\pm$4.8} & \srcip{\textbf{56.5}}{$\pm$4.8} & \srcip{\textbf{71.0}}{$\pm$4.4} & \srcip{\textbf{64.0}}{$\pm$4.7} & \srcip{\textbf{55.0}}{$\pm$4.9} & \srcip{\textbf{37.8}}{$\pm$4.7} & \srcip{\textbf{26.8}}{$\pm$4.3} & \srcip{\textbf{76.2}}{$\pm$4.2} & \srcip{\textbf{70.2}}{$\pm$4.5} & \srcip{\textbf{67.2}}{$\pm$4.6} & \srcip{\textbf{46.0}}{$\pm$4.9} & \srcip{\textbf{36.5}}{$\pm$4.7} \\
    \specialrule{0.6pt}{2pt}{2pt}

    GaussGym \cite{escontrela2025gaussgym} blind
      & \srcip{42.5}{$\pm$4.8} & \srcip{40.8}{$\pm$4.8} & \srcip{32.8}{$\pm$4.6} & \srcip{22.0}{$\pm$4.0} & \srcip{\underline{18.5}}{$\pm$3.8} & \srcip{13.0}{$\pm$3.3} & \srcip{11.8}{$\pm$3.2} & \srcip{9.0}{$\pm$2.8} & \srcip{7.8}{$\pm$2.6} & \srcip{3.2}{$\pm$1.8} & \srcip{20.8}{$\pm$4.0} & \srcip{17.8}{$\pm$3.7} & \srcip{14.5}{$\pm$3.5} & \srcip{9.5}{$\pm$2.9} & \srcip{5.0}{$\pm$2.2} \\
    GaussGym \cite{escontrela2025gaussgym} RGB
      & \srcip{36.0}{$\pm$4.7} & \srcip{33.0}{$\pm$4.6} & \srcip{29.0}{$\pm$4.4} & \srcip{18.5}{$\pm$3.8} & \srcip{14.5}{$\pm$3.5} & \srcip{10.0}{$\pm$3.0} & \srcip{9.0}{$\pm$2.8} & \srcip{7.0}{$\pm$2.5} & \srcip{4.8}{$\pm$2.1} & \srcip{\underline{3.8}}{$\pm$1.9} & \srcip{18.0}{$\pm$3.8} & \srcip{15.8}{$\pm$3.6} & \srcip{14.8}{$\pm$3.5} & \srcip{9.5}{$\pm$2.9} & \srcip{7.5}{$\pm$2.6} \\
    {\setlength{\extrarowheight}{0pt}\begin{tabular}[c]{@{}l@{}}GaussGym \cite{escontrela2025gaussgym} +\\ \quad RGB splat finetune (\textit{physics})\end{tabular}}
      & \srcip{\textbf{57.5}}{$\pm$4.8} & \srcip{\textbf{53.2}}{$\pm$4.9} & \srcip{\textbf{46.2}}{$\pm$4.9} & \srcip{\underline{27.5}}{$\pm$4.4} & \srcip{17.2}{$\pm$3.7} & \srcip{\underline{19.2}}{$\pm$3.9} & \srcip{\textbf{20.0}}{$\pm$3.9} & \srcip{\underline{15.8}}{$\pm$3.6} & \srcip{\underline{8.0}}{$\pm$2.7} & \srcip{3.5}{$\pm$1.8} & \srcip{\textbf{24.0}}{$\pm$4.2} & \srcip{\textbf{27.5}}{$\pm$4.4} & \srcip{\textbf{24.5}}{$\pm$4.2} & \srcip{\underline{14.2}}{$\pm$3.4} & \srcip{\underline{7.8}}{$\pm$2.6} \\
    {\setlength{\extrarowheight}{0pt}\begin{tabular}[c]{@{}l@{}}GaussGym \cite{escontrela2025gaussgym} +\\ \quad RGB splat finetune (\textit{hayley})\end{tabular}}
      & \srcip{\underline{54.8}}{$\pm$4.9} & \srcip{\underline{48.8}}{$\pm$4.9} & \srcip{\underline{40.5}}{$\pm$4.8} & \srcip{\textbf{28.0}}{$\pm$4.4} & \srcip{\textbf{19.2}}{$\pm$3.9} & \srcip{\textbf{20.0}}{$\pm$3.9} & \srcip{\underline{18.5}}{$\pm$3.8} & \srcip{\textbf{16.2}}{$\pm$3.6} & \srcip{\textbf{12.5}}{$\pm$3.2} & \srcip{\textbf{6.2}}{$\pm$2.4} & \srcip{\underline{23.5}}{$\pm$4.1} & \srcip{\underline{26.2}}{$\pm$4.3} & \srcip{\underline{23.0}}{$\pm$4.1} & \srcip{\textbf{19.2}}{$\pm$3.9} & \srcip{\textbf{14.5}}{$\pm$3.5} \\
    \bottomrule
  \end{tabular*}
  \caption{Success rate (\%, higher is better) on the three Gaussian-splat scenes at each commanded velocity (m\,s$^{-1}$; 400 (physics), 400 (hayley), 400 (commerce) episodes per cell). Velocities of 1.5 and 2.0\,m\,s$^{-1}$ are outside the training range. Smaller numbers give the half-width of the 95\% Wilson score interval (percentage points). Within each method family, best results are in \textbf{bold} and second best are \underline{underlined}.}
  \label{tab:sim2sim_speed_splat}
\end{sidewaystable*}

\begin{figure*}[t]
  \centering
  \includegraphics[width=\textwidth]{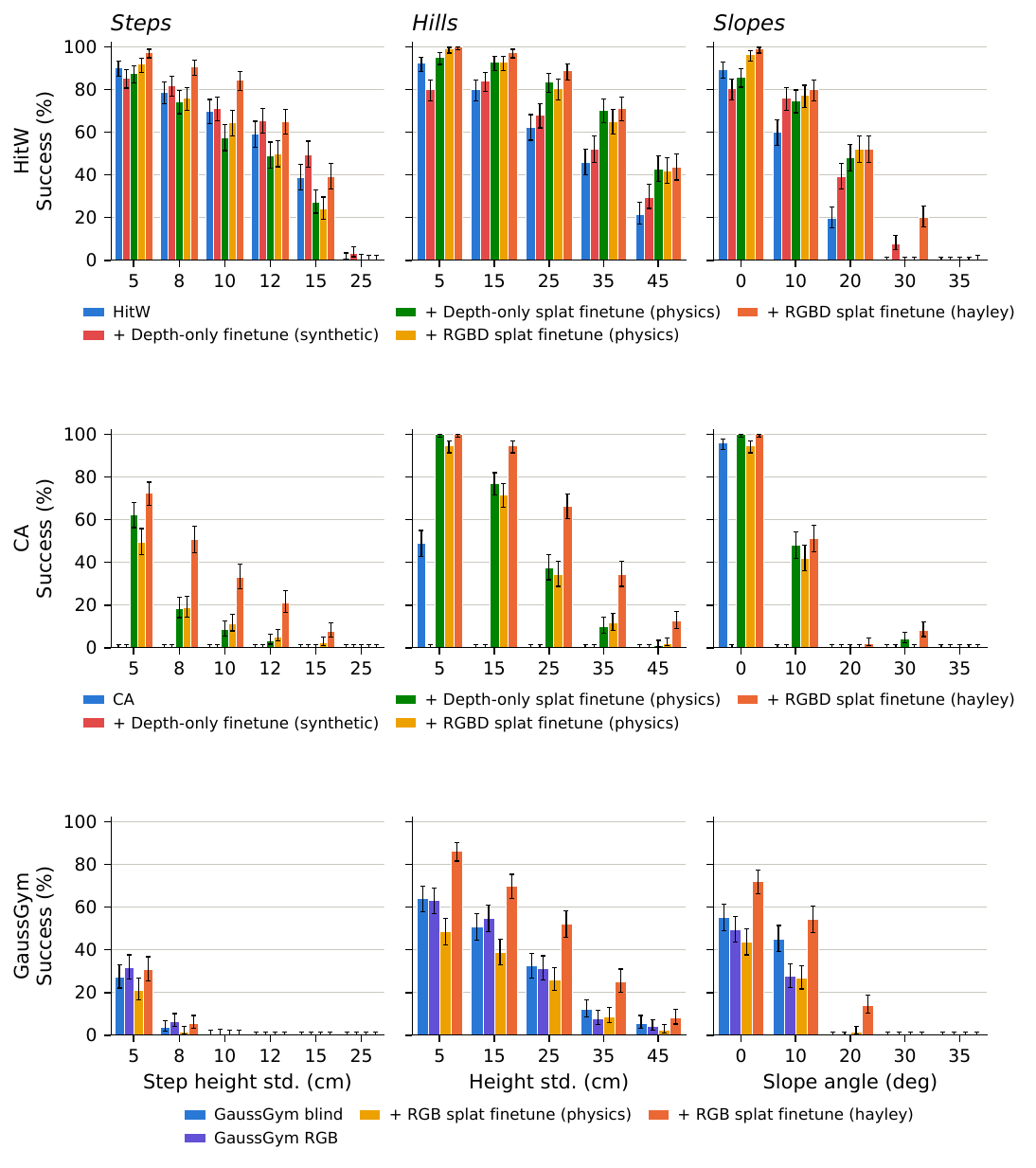}
  \caption{\textbf{Success rate} (\%) $\uparrow$ vs. terrain difficulty of the \textcolor{barblue}{\textbf{base}} policy and each finetuned variant: \textcolor{barred}{\textbf{Depth-only (synthetic)}}, \textcolor{bargreen}{\textbf{Depth-only (physics)}}, \textcolor{baryellow}{\textbf{ RGB-D (physics)}} and \textcolor{barorange}{\textbf{RGB-D (hayley)}} on three synthetic terrains: \textit{Steps}, \textit{Hills} and \textit{Slopes}. \textcolor{barviolet}{\textbf{GaussGym RGB}} is the original GaussGym checkpoint with RGB and proprioceptive input
  that is finetuned on splat environments for our two finetuned policies.}
  \label{fig:success_rate_vs_difficulty_synthetic}
\end{figure*}

\begin{figure*}[t]
  \centering
  \includegraphics[width=\textwidth]{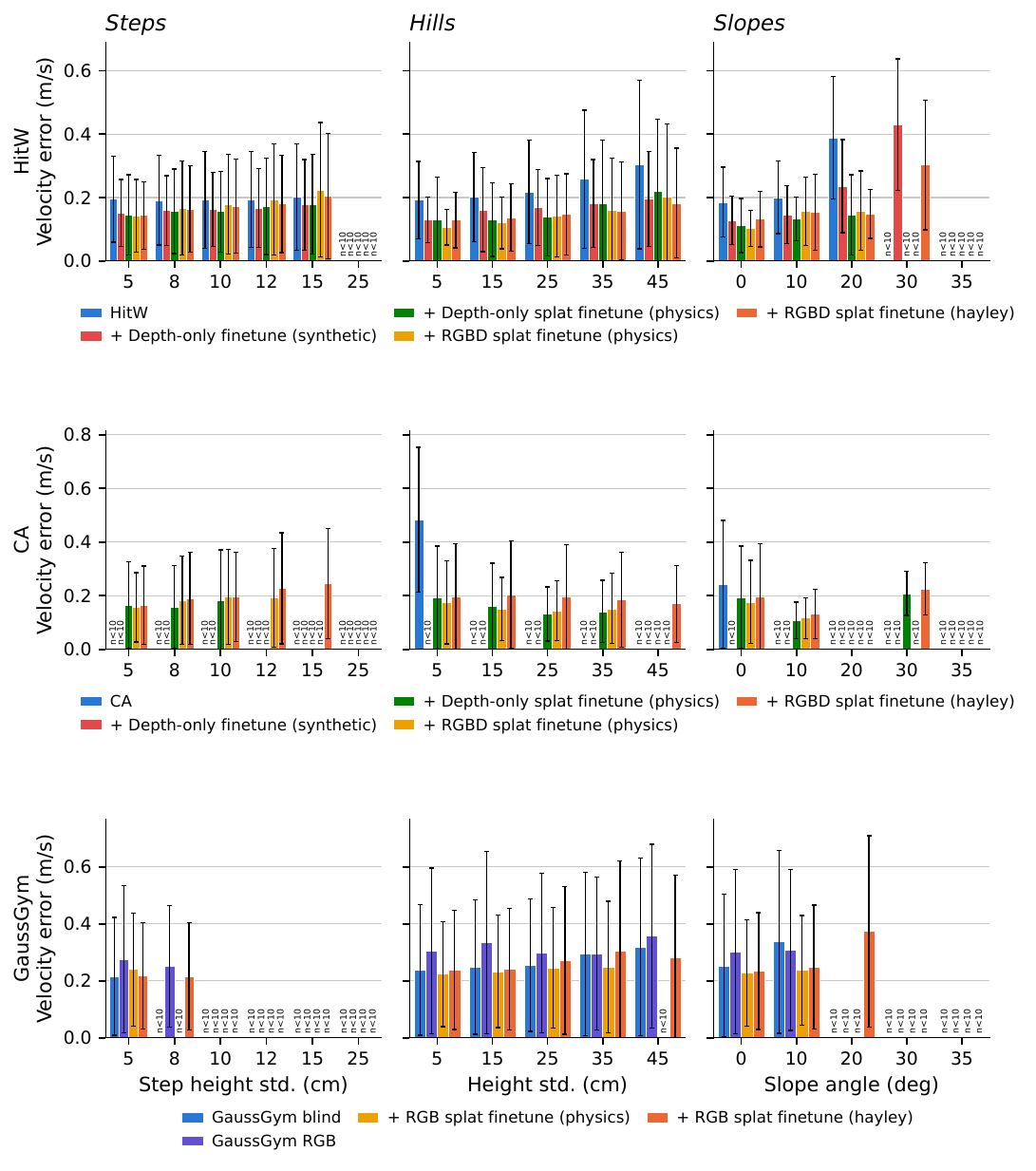}
  \caption{\textbf{Velocity tracking error} $\downarrow$ vs. terrain difficulty of the \textcolor{barblue}{\textbf{base}} policy and each finetuned variant: \textcolor{barred}{\textbf{Depth-only (synthetic)}}, \textcolor{bargreen}{\textbf{Depth-only (physics)}}, \textcolor{baryellow}{\textbf{ RGB-D (physics)}} and \textcolor{barorange}{\textbf{RGB-D (hayley)}} on three synthetic terrains: \textit{Steps}, \textit{Hills} and \textit{Slopes}. \textcolor{barviolet}{\textbf{GaussGym RGB}} is the original GaussGym checkpoint with RGB and proprioceptive input
  that is finetuned on splat environments for our two finetuned policies.}
  \label{fig:vel_rmse_vs_difficulty_synthetic}
\end{figure*}

\section{Additional qualitative runs}

\begin{figure*}[t]
  \centering
  \includegraphics[width=\textwidth]{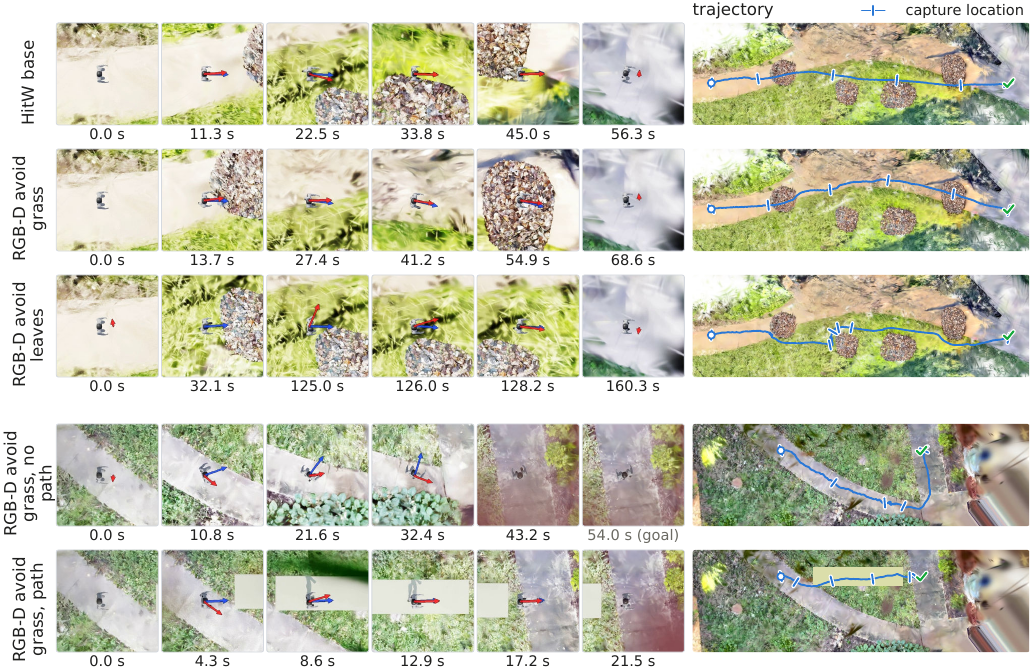}
  \caption{Comparison of trajectories taken by HitW models when trained to avoid specific terrain (i.e., grass and leaves) and when given a direct path over such terrain versus having to navigate around it.}
  \label{fig:avoid_in_detail}
\end{figure*}

Figure \ref{fig:avoid_in_detail} visualizes the trajectories HitW finetunes follow based on the terrain type they were trained to avoid. The base RGB-D model follows a roughly straight path to the goal. The RGB-D model trained to avoid grass begins its trajectory similar to the base model. However, when it reaches the edge of the grass, instead of cutting through it, it follows the pavement until it reaches the goal. The RGB-D model trained to avoid leaves maneuvers around leaf piles. 
When the RGB-D model trained to avoid grass is given no straight path to its goal, it follows the U-shaped pavement instead of taking the shortest path straight through the grass to the goal. In comparison, when grass is hidden and the model is given a shortcut to the goal, the model takes a direct path to it.

\end{document}